\documentclass{article}
\usepackage[T1]{fontenc}   %

\usepackage{microtype}
\usepackage{graphicx}
\usepackage{subcaption}
\usepackage{booktabs}
\usepackage{array}
\usepackage{colortbl}
\usepackage{placeins}            %
\usepackage{hyperref}
\usepackage{xurl}             %

\usepackage[preprint]{icml2026}

\usepackage{amsmath}
\usepackage{amssymb}
\usepackage{mathtools}
\usepackage{xcolor}
\usepackage{tikz}
\usetikzlibrary{arrows.meta,positioning,fit,decorations.pathreplacing,calc}
\usepackage[capitalize,noabbrev]{cleveref}
\usepackage[normalem]{ulem}

\newif\ifdraftmarks \draftmarkstrue

\newcommand{\ours}{PiedPiperKV}          %
\newcommand{\bellows}{BellowsKV}
\newcommand{\xkv}{xKV}

\newcommand{\E}{E}                       %
\newcommand{\D}{D}                       %

\newcommand{\xh}{\hat{x}}
\newcommand{\xt}{\tilde{x}}
\newcommand{\lat}{z}                       %
\newcommand{\KL}{\mathrm{KL}}
\newcommand{\rot}{\mathrm{RoPE}}          %
\newcommand{\by}{\ensuremath{\times}}                 %

\newcommand{\grp}[2]{\addlinespace[3pt]\multicolumn{#1}{@{}l}{\emph{#2}}\\}   %
\newcommand{\tnote}[1]{\par\smallskip\parbox{\linewidth}{\footnotesize #1}}   %

\newcommand{\cfgi}{\ours-16}
\newcommand{\cfgii}{\ours-32}
\newcommand{\cfgiii}{\ours-64}
\newcommand{\cfgiv}{\ours-128}
\newcommand{\sizeA}{27\by}                 %
\newcommand{\sizeB}{47\by}                 %
\newcommand{\sizeC}{74\by}                 %
\newcommand{\bcII}{30\by}                  %
\newcommand{\keptLlamaA}{98.7\%}         %
\newcommand{\keptLlamaB}{98.9\%}         %

\newcommand{\keptAvgA}{97.7\%}             %
\newcommand{\keptAvgB}{96.9\%}             %

\newcommand{\tokenBytes}{131\,kB}
\newcommand{\contextBytes}{4.2\,GB}        %
\newcommand{\millionBytes}{131\,GB}        %

\newcommand{\biasBytes}{1\,MB}

\newcommand{\slowdown}{1.6 to 2.3 times}

\newcommand{\mapsBytes}{268\,MB}

\newcommand{\longbenchrows}{%
\midrule
\textbf{Llama-3.1-8B} & 1\by & 47.5 & 55.4 & 28.7 & 57.7 & 28.6 & 47.2 & 100.0 & 34.4 & 25.3 & 65.3 & 55.0 & 49.5 & 100.0 \\
\midrule
TurboQuant, 2 bits & 7\by & 46.3 & 51.8 & 27.3 & 54.1 & 29.4 & 47.5 & 99.0 & 31.4 & 25.3 & 62.3 & 50.0 & 47.7 & 96.3 \\
\xkv$^{b}$ & 16\by & 39.7 & 45.4 & 23.1 & 48.0 & 25.1 & 27.7 & 97.5 & 23.6 & 23.9 & 61.6 & 49.4 & 42.3 & 83.3 \\
\bellows, no training & 9\by & 45.0 & 52.4 & 27.9 & 57.4 & 27.2 & 48.5 & 99.5 & 32.3 & 25.6 & 64.3 & 54.9 & 48.6 & 98.0 \\
\bellows, trained & 12\by & 43.7 & 52.4 & 27.8 & 55.9 & 28.1 & 46.4 & 99.5 & 28.3 & 24.4 & 63.8 & 54.2 & 47.7 & 95.5 \\
\bellows, extrapolated$^{d}$ & 22\by & 42.4 & 49.6 & 27.0 & 54.1 & 26.9 & 44.0 & 99.5 & 24.6 & 23.9 & 61.5 & 53.4 & 46.1 & 91.9 \\
\bellows, extrapolated$^{d}$ & 35\by & 35.0 & 39.1 & 25.2 & 53.9 & 25.3 & 45.5 & 99.5 & 19.6 & 22.6 & 58.9 & 50.1 & 43.1 & 85.2 \\
\bellows, published & 14\by & 45.0 & 54.9 & 27.6 & 57.1 & 27.5 & 47.9 & 100.0 & 32.2 & 24.9 & 65.1 & 54.5 & 48.8 & 98.0 \\
\bellows, published & 18\by & 44.8 & 54.6 & 28.3 & 56.5 & 28.9 & 47.0 & 100.0 & 32.2 & 24.8 & 66.0 & 54.4 & 48.9 & 98.4 \\
\bellows, published & 20\by & 43.5 & 53.5 & 28.6 & 56.4 & 28.7 & 45.6 & 100.0 & 32.2 & 24.8 & 65.2 & 54.6 & 48.5 & 97.6 \\
\cfgii & 27\by & 44.7 & 53.6 & 26.7 & 56.7 & 28.5 & 46.6 & 99.5 & 32.1 & 25.9 & 69.3 & 57.0 & 49.1 & 98.7 \\
\rowcolor{black!10}\cfgiii & 47\by & 45.3 & 54.0 & 26.5 & 55.7 & 29.8 & 45.2 & 98.7 & 32.0 & 25.8 & 70.7 & 57.3 & 49.2 & \textbf{98.9} \\
\cfgiv & 74\by & 44.1 & 51.2 & 27.2 & 56.5 & 33.5 & 44.4 & 89.5 & 28.6 & 25.7 & 70.0 & 60.2 & 48.3 & 98.2 \\
\midrule
\textbf{Mistral-7B} & 1\by & 37.3 & 47.1 & 24.8 & 50.2 & 29.0 & 38.0 & 97.5 & 34.0 & 25.3 & 58.0 & 61.2 & 45.7 & 100.0 \\
\midrule
TurboQuant, 2 bits & 7\by & 34.6 & 49.5 & 23.6 & 50.5 & 27.4 & 37.3 & 92.5 & 31.0 & 24.8 & 55.6 & 62.5 & 44.5 & 97.1 \\
\bellows, no training & 9\by & 34.6 & 46.9 & 23.9 & 50.9 & 26.7 & 37.3 & 94.5 & 32.3 & 25.2 & 59.0 & 61.1 & 44.8 & 97.7 \\
\bellows, published & 14\by & 35.1 & 48.6 & 23.9 & 49.7 & 28.1 & 37.7 & 95.0 & 31.8 & 25.2 & 57.2 & 61.8 & 44.9 & 98.1 \\
\bellows, published & 18\by & 35.4 & 47.6 & 23.8 & 50.0 & 27.8 & 38.2 & 94.0 & 31.9 & 24.7 & 56.8 & 62.2 & 44.8 & 97.8 \\
\bellows, published & 20\by & 36.1 & 47.3 & 24.1 & 50.0 & 27.5 & 37.7 & 92.0 & 31.8 & 25.2 & 57.4 & 62.4 & 44.7 & 97.9 \\
\rowcolor{black!10}\cfgii & 27\by & 36.5 & 48.7 & 23.9 & 51.0 & 27.5 & 37.9 & 96.5 & 32.3 & 25.3 & 56.2 & 60.8 & 45.1 & \textbf{98.6} \\
\cfgiii & 48\by & 37.3 & 47.8 & 24.6 & 51.5 & 26.1 & 37.9 & 94.3 & 31.8 & 25.3 & 56.6 & 61.5 & 45.0 & 98.3 \\
\cfgiv & 76\by & 34.8 & 46.3 & 25.5 & 49.4 & 25.3 & 37.2 & 81.8 & 28.9 & 25.0 & 54.6 & 60.7 & 42.7 & 94.5 \\
\midrule
\textbf{Qwen2.5-7B} & 1\by & 43.9 & 49.4 & 27.5 & 58.1 & 30.3 & 47.5 & 100.0 & 34.3 & 24.2 & 66.3 & 65.9 & 49.8 & 100.0 \\
\midrule
TurboQuant, 2 bits$^{a}$ & 7\by & 38.1 & 44.1 & 25.4 & 54.2 & 26.4 & 37.5 & 93.0 & 31.3 & 23.0 & 66.4 & 54.8 & 44.9 & 90.0 \\
\xkv$^{b}$ & 16\by & 37.6 & 49.1 & 23.7 & 53.3 & 26.7 & 40.5 & 99.0 & 30.0 & 22.5 & 61.8 & 58.6 & 45.7 & 90.9 \\
\bellows, published & 13\by & 44.2 & 48.0 & 26.6 & 57.3 & 30.1 & 46.9 & 99.0 & 32.1 & 24.2 & 61.4 & 62.3 & 48.4 & 97.3 \\
\bellows, published & 17\by & 43.1 & 48.8 & 26.7 & 57.3 & 29.3 & 46.2 & 98.0 & 32.0 & 24.6 & 62.6 & 61.5 & 48.2 & 97.0 \\
\bellows, published & 19\by & 43.7 & 47.3 & 27.5 & 57.9 & 30.0 & 45.8 & 98.0 & 31.9 & 24.2 & 58.6 & 62.4 & 47.9 & 96.8 \\
\rowcolor{black!10}\cfgi & 15\by & 40.0 & 47.7 & 28.1 & 57.9 & 31.5 & 43.8 & 99.7 & 32.5 & 24.4 & 66.6 & 62.9 & 48.6 & \textbf{97.9} \\
\cfgii & 27\by & 39.5 & 46.2 & 27.5 & 56.1 & 29.1 & 42.5 & 99.2 & 31.8 & 24.5 & 67.5 & 60.9 & 47.7 & 95.7 \\
\cfgiii & 47\by & 38.9 & 46.8 & 26.8 & 55.9 & 29.7 & 44.0 & 99.2 & 30.6 & 24.0 & 63.5 & 52.6 & 46.5 & 93.6 \\
\cfgiv & 74\by & 36.8 & 43.8 & 26.0 & 55.9 & 29.1 & 41.4 & 87.2 & 25.8 & 23.5 & 65.1 & 59.2 & 44.9 & 90.3 \\
\midrule
\textbf{Llama-3.1-70B (4-bit)$^{c}$} & 1\by & 44.1 & 52.5 & 25.7 & 56.3 & 28.2 & 52.5 & 98.5 & 34.7 & 24.3 & 75.2 & 65.5 & 50.7 & 100.0 \\
\midrule
\cfgii & 27\by & 42.9 & 51.5 & 25.3 & 56.2 & 28.1 & 53.3 & 97.8 & 31.7 & 24.6 & 76.6 & 68.4 & 50.6 & 99.4 \\
\cfgiii & 47\by & 43.3 & 51.8 & 25.7 & 54.9 & 27.9 & 52.6 & 97.8 & 31.4 & 24.7 & 76.6 & 67.8 & 50.4 & 99.2 \\
\cfgiv & 74\by & 43.7 & 50.9 & 26.7 & 55.7 & 27.5 & 52.2 & 96.8 & 30.0 & 24.0 & 77.8 & 66.4 & 50.1 & 98.6 \\
}

\icmltitlerunning{Healing Unlocks Deep Cross-Layer KV Cache Compression}

\begin{document}

\twocolumn[
  \icmltitle{Healing Unlocks Deep Cross-Layer KV Cache Compression}

  \icmlsetsymbol{equal}{*}

  \begin{icmlauthorlist}
    \icmlauthor{Denys Ruban}{mvc}
    \icmlauthor{Sukhbinder Singh}{mvc}
    \icmlauthor{Rom\'an Or\'us}{mvc0}
  \end{icmlauthorlist}

  \icmlaffiliation{mvc0}{Multiverse Computing, San Sebasti\'an, Spain}
  \icmlaffiliation{mvc}{Multiverse Computing, Toronto, Ontario, Canada}
  \icmlcorrespondingauthor{Denys Ruban}{denys.ruban@multiversecomputing.com}

  \icmlkeywords{language models, long context, key-value cache, compression, inference memory}

  \vskip 0.3in
]

\printAffiliationsAndNotice{}

\begin{abstract}
Key-value (KV) caching allows an autoregressive language model to generate tokens without recomputing its context, but the cache grows linearly with sequence length, so that GPU memory becomes the bottleneck.
Existing compression methods rely on token eviction, quantization, system-level paging, or low-rank and cross-layer sharing, but those that share a compact representation across layers have so far been reported only up to 20\by{} compression (without token eviction).
Here we overcome this limit by storing a single compact latent vector per token for each block of 16 consecutive layers.
Lightweight linear encoders and decoders map each block's keys and values into this shared latent space and reconstruct individual layers on the fly, so that the full cache is never materialized during inference.
These maps are trained offline, once per model, by \emph{healing}, that is, by distilling the output logits and hidden states obtained with the exact cache while the model weights are kept frozen.
On LongBench, three models retain \keptAvgA{} of their average score at \sizeA{} compression and \keptAvgB{} at \sizeB{}.
Llama-3.1-8B and Mistral-7B keep at least as much of their score at \sizeB{} as the strongest prior method reports at 20\by, and Qwen2.5-7B does so at \sizeA{} with a longer healing recipe.
With a cheap per-context correction, a long-context model answers retrieval queries over one and two million tokens with no measurable loss.
However, generation is \slowdown{} slower, and multi-document search loses 3 to 14 points of accuracy at 30\by{} compression and above.
\end{abstract}

\section{Introduction}
\label{sec:intro}

\begin{figure}[t]
\centering
\includegraphics{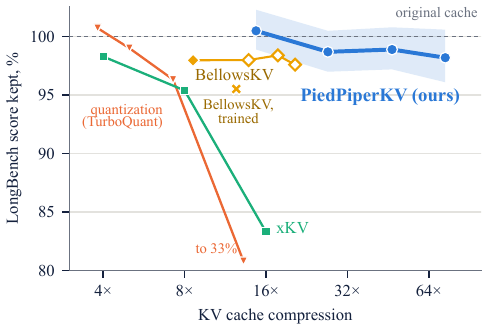}
\caption{Share of the LongBench score kept by PiedPiperKV (our KV cache compression) on Llama-3.1-8B.
Its 95\% interval (band) contains the score of the original cache up to \sizeC, beyond the range of earlier methods that keep every token.
Open diamonds: numbers published by \bellows; cross: its trained release.}
\label{fig:teaser}
\end{figure}

A Transformer language model \citep{vaswani2017attention} generates one token at a time, and each new token attends to all tokens before it.
To avoid recomputing the context at every step, inference systems cache what the attention layers computed for earlier tokens \citep{pope2022scaling}.
In each layer, every token leaves a \emph{key}, which later tokens use to decide how much to attend to it, and a \emph{value}, which they receive when they do.
Together these form the key-value (KV) cache.

The KV cache grows linearly with the context.
For a context of $T$ tokens it takes
\begin{equation}
S = T \times 2L \times C \times b \quad \text{bits},
\label{eq:size}
\end{equation}
where $L$ is the number of layers, the factor 2 counts keys and values, $C$ is the width of one key or value (the number of attention heads that hold keys and values, times the width of a head) and $b$ is the bit width of a stored number.
Llama-3.1-8B has $L = 32$ and $C = 8 \times 128 = 1024$, so at $b = 16$ it stores \tokenBytes{} per token.
A 32{,}000-token context therefore takes \contextBytes, and a million tokens take \millionBytes, eight times the model's own weights and close to the full memory of a 141\,GB NVIDIA H200.
Serving systems find that KV cache memory, not computation, limits how many requests a GPU can serve at once \citep{kwon2023vllm,pope2022scaling}.
This problem becomes more important as models are built for contexts of millions of tokens \citep{gemini2024,xu2025ultralong}.
KV cache compression has therefore become a research area of its own \citep{shi2024keep,li2025survey}.

Existing methods either stop at moderate compression or pay for more with accuracy.
Quantization lowers the bit width $b$, yet it still stores every number, and it breaks down below 2 bits \citep{liu2024kivi,zandieh2025turboquant}.
Low-rank methods lower the width $C$ inside each layer and stay accurate up to about 3\by{} \citep{chang2024palu,lesens2025kqsvd}.
A third line of work observes that neighboring layers compute their keys and values from nearly the same hidden state, and shares a representation across layers, which reduces the factor $L$ \citep{liu2024minicache,chang2025xkv}.
The strongest of these, \bellows{} \citep{zhang2026bellowskv}, maps 2 to 4 layers to a shared latent with a closed-form fit, that is, a decomposition computed once from sample texts without training, and reports 97.8\% of the original LongBench score at 14\by{} compression.

Going further is hard for three reasons.
First, a compressed cache must preserve the model's behavior and not only its stored values: a small error in a key passes through the softmax of attention and can move attention to a different token \citep{lesens2025kqsvd}.
Second, the compressed cache has to be usable during inference, without the full cache being held in memory first.
This is hardest for the keys, which are rotated according to their position (RoPE; \citealp{su2021roformer}) before attention compares them with a query.
Third, an error that is negligible at 32{,}000 tokens can accumulate over a million.

In this paper we ask how far cross-layer sharing can go when the linear maps are trained for the model's behavior.
Our method divides the layers into \emph{blocks} of $n$ consecutive layers and stores, for each block, a single small \emph{latent} vector per token for the keys and another for the values.
A linear encoder writes the block's keys into the latent, and a linear decoder reads the keys of each layer back.
We use $n = 16$, so that a 32-layer model has two blocks.

The maps start from the same kind of closed-form fit as \bellows.
We then train them with the model frozen, so that the model reading the compressed cache produces the same output logits as the model reading the original cache, and at high compression also the same hidden states.
We call this training \emph{healing}, after the short retraining that repairs a model once its weights are truncated \citep{tomut2024compactifai} or its layers are removed \citep{gromov2024unreasonable}.
Healing runs once per model on ordinary text and takes between ten minutes and two GPU hours, depending on the compression; the maps are then fixed for every input.
We refer to our KV compression pipeline as ``PiedPiperKV''.\footnote{\textit{Silicon Valley} (TV series), HBO.}

We evaluate on LongBench \citep{bai2024longbench}, on the multi-document search benchmark BrowseComp-Plus \citep{chen2025browsecompplus} and on retrieval over contexts of up to two million tokens, against \bellows, \xkv{} \citep{chang2025xkv} and the quantizer TurboQuant \citep{zandieh2025turboquant}, and on the tasks of KVTC \citep{staniszewski2025kvtc} against its published numbers.
\Cref{fig:teaser} summarizes the main result.
Our method also has clear limits, which we report: generation is slower than with the original cache, and the search benchmark loses accuracy above the lowest compression.

\subsection{Contributions}
\begin{itemize}
  \item \textbf{A healed latent shared by 16 layers.}
  A healed linear latent for a block of 16 layers keeps \keptAvgA{} of the LongBench score at \sizeA{} and \keptAvgB{} at \sizeB, on average over three model families.
  On the two models that the released code of \bellows{} supports, this is the accuracy of that code at three to five times its compression (\sizeA{} and \sizeB{} against 9\by).
  The paper of \bellows{} reports 97.8\% at 14\by{} and 97.4\% at 20\by{} with settings that are not released; Llama-3.1-8B and Mistral-7B keep at least as much as its 20\by{} figures at \sizeB, more than twice the compression, and Qwen2.5-7B does so at \sizeA{} with a longer healing recipe.
  \item \textbf{Sharing the latent vs.\ healing.}
  Sharing the latent matters at every compression: on Llama-3.1-8B, one latent per layer of the same size loses 8 to 9 LongBench points at \sizeA{} and \sizeB, and 22 at \sizeC.
  Sharing a latent within blocks of 16 layers instead of only 4 (as in \bellows), and then healing it, matter mostly at \sizeC, contributing 6.5 and 7.5 points, against at most 2.5 below it (\cref{sec:ablations}).
  \item \textbf{Inference without the full cache.}
  As in \bellows, the latents are built block by block while the prompt is read, and generation reads values in latent form.
  We show that this carries over to blocks of 16 layers.
  \item \textbf{Million-token contexts on one GPU.}
  A small per-context correction of the values, together with look-up exercises in healing (synthetic questions about facts placed earlier in the text), makes the compressed cache as accurate as the original at one and two million tokens.
\end{itemize}

\subsection{Concurrent Work}

Sharing a latent across layers through linear maps, a central component of our method, was proposed by \bellows{} \citep{zhang2026bellowskv}.
We also initialize our maps as \bellows{} does, with its closed-form fit.
The published method stops there: it has no healing, and it shares a latent among only 2 to 4 layers.
On November 24th, 2026, its authors released code, not yet described in their paper, for a version that also trains the maps, which is what we call healing.
We refer to this version as the \emph{trained release}.

Against the trained release, our method makes the opposite trade.
The trained release trains a latent for two layers so that keys need not be rebuilt, and gains generation \emph{speed} at 12\by{} to 13\by{} compression.
Ours trains a latent for a block of 16 layers, and gains \emph{compression} at a cost in speed.

Four results separate the two methods.
First, the published \bellows{} uses closed-form maps and shares a latent among at most 4 layers.
In our ablation, each of these two choices loses accuracy at \sizeC{} (\cref{sec:ablations}).
Second, the trained release does not reach our accuracy at higher compression.
We built its higher-compression configurations with the authors' own script, with pairs of layers and its first training stage only.
On Llama-3.1-8B the release then keeps 91.9\% of the LongBench score at 22\by{} and 85.2\% at 35\by{}, whereas ours keeps \keptLlamaA{} at \sizeA{} and \keptLlamaB{} at \sizeB{} (\cref{tab:bellows-sizes}).
Third, on multi-document search the trained release loses 26.7 points where our cache loses 4.3 on the same prompts (\cref{sec:longbench}).
Fourth, at one and two million tokens our \emph{value correction} makes the cache near lossless, whereas the training-free \bellows{} loses 15 to 20 points.
Without the correction, our own cache loses 15 points at one million tokens (\cref{sec:long}).
\Cref{app:baselines} compares the two methods in detail.

\section{Related Work}
\label{sec:related}
Most methods reduce one factor of \cref{eq:size}, one layer at a time.

\textbf{Quantization.}
It lowers the bit width $b$ and keeps $2LC$ numbers per token.
KIVI \citep{liu2024kivi} rounds keys and values from $b = 16$ down to 2 or 4 bits without training.
TurboQuant \citep{zandieh2025turboquant} applies one fixed, randomly drawn rotation to every vector before rounding, which brings the error close to the optimum for a given $b$.

\textbf{Low-rank compression.}
Low-rank methods lower the width $C$ instead.
An encoder matrix maps each key or value to $r < C$ numbers, which are stored, and a decoder matrix maps them back to $C$ numbers when attention reads them.
Palu \citep{chang2024palu} obtains both by factorizing the weight matrix that computes the keys or values, so the model produces the $r$ numbers directly.
KQ-SVD \citep{lesens2025kqsvd} and BELT \citep{liu2026belt} fit them so that the attention weights, and not only the keys, stay close to the original.
\citet{wang2026heal} fine-tunes the encoder after such a factorization and also calls this step healing.
All of these methods treat every layer separately, so a token still stores $2Lr$ numbers, and their reported accuracy holds up to a ratio $C/r$ of about 3.

\textbf{Sharing across layers.}
A third family of KV cache compression methods reduces the factor $L$.
A group of $n$ neighboring layers shares one stored vector of $R$ numbers per token, so the count per token falls from $2LC$ to $2(L/n)R$, which is $r = R/n$ numbers per layer.
MiniCache \citep{liu2024minicache} merges the caches of pairs of neighboring layers directly ($n = 2$, with $R$ close to $C$).
\xkv{} \citep{chang2025xkv} computes a shared low-rank basis for a group of layers on each prompt and stores $R$ coefficients per token for the group; the basis is computed from the full cache, which must therefore exist before it is compressed.
VFold \citep{verma2026vfold} shares the values of $n = 2$ or 4 layers and leaves the keys unchanged, so it shrinks only the value half of the cache.
\bellows{} \citep{zhang2026bellowskv} is the closest to our work: it maps the hidden states of $n = 2$ to 4 neighboring layers to a latent per token with a closed-form fit, quantizes the latent to lower $b$ as well, and reads each layer back with a linear map.
In contrast to these methods, we share a latent across $n = 16$ layers, with $r$ between $C/8$ and $C/32$ and $b$ of 8 or 4 bits, and we train its maps so that a latent this small preserves the model's outputs.
Transformer-FSQ \citep{szecsenyi2026fsq} also trains an encoder and a decoder on a frozen model, with $b = 4$ in the training loop, but for each layer separately ($n = 1$); it names cross-layer sharing as future work.

\textbf{Orthogonal directions.}
Eviction methods lower the remaining factor $T$: they drop tokens that later text is unlikely to attend to \citep{li2024snapkv}.
Eviction leaves the representation of the stored tokens unchanged, so it combines with every method above.
\bellows{}, for example, reports an average of 98\% of the original LongBench score at about 27\by{} when it also drops half of the tokens.
Without dropping tokens, the highest compression it reports is 20\by.
In this paper, we keep every token.
KVTC \citep{staniszewski2025kvtc} compresses a cache for storage with a transform and entropy coding, which lowers the average number of bits per stored number.
However, the full cache must be restored before the model can use it, so the compressed cache cannot be used during inference.

Finally, some architectures are trained from the start with a latent KV cache in every layer, as in the multi-head latent attention (MLA) of DeepSeek-V2 \citep{deepseek2024v2}, whereas the methods above, including ours, apply to a model that is already trained.

\section{Background}
\label{sec:background}

Consider a model with $L$ attention layers and a context of $T$ tokens.
Keys and values have width $C = n_h \cdot d_h$, where $n_h$ is the number of KV heads and $d_h$ is the head dimension.
For instance, Llama-3.1-8B and Mistral-7B have $n_h = 8$ and $d_h = 128$, hence $C = 1024$, and Qwen2.5-7B has $n_h = 4$ and $C = 512$.
Layer $\ell$ receives a hidden state $h_{\ell-1, t}$ (the current state of the residual stream) for every token $t$ and, after a normalization that we leave out of the notation, multiplies it by three weight matrices to obtain a query, a key and a value:
\begin{equation*}
q_{\ell,t} = h_{\ell-1,t} W_Q, \;\;
k_{\ell,t} = h_{\ell-1,t} W_K, \;\;
v_{\ell,t} = h_{\ell-1,t} W_V .
\end{equation*}

To process the token at position $u$, the layer compares its query with the key of every token $t \le u$.
Each comparison gives a score $s_t$, and a softmax turns the scores into weights $a_t$ that sum to one:
\begin{equation}
\begin{aligned}
s_t &= \frac{1}{\sqrt{d_h}}\; \rot_u(q_{\ell,u}) \cdot \rot_t(k_{\ell,t}), \\
a_t &= \frac{\exp(s_t)}{\sum_{t' \le u} \exp(s_{t'})} .
\end{aligned}
\label{eq:attention}
\end{equation}
Here, Rotary Position Embedding (RoPE) \citep{su2021roformer} encodes the position $t$ of a token as a rotation $\rot_t$.
This rotation acts on the $d_h$ coordinates of a head in pairs: it rotates the $j$-th pair by the angle $t\,\theta_j$, where the frequencies $\theta_j$ are fixed.
Because a query $q$ at position $u$ and a key $k$ at position $t$ are each rotated by their own position, their score is
\begin{equation*}
\rot_u(q) \cdot \rot_t(k) = q \cdot \rot_{t-u}(k) ,
\end{equation*}
which depends on the two positions only through their difference $t-u$.

The values get averaged with the weights in \cref{eq:attention}:
\begin{equation}
o_{\ell,u} = \sum_{t \le u} a_t\, v_{\ell,t} .
\label{eq:output}
\end{equation}

Keys and values of earlier tokens do not change while the model generates, so they can be stored in order to save the computation.
This is the KV cache: $\rot_t(k_{\ell,t})$ and $v_{\ell,t}$ for all layers and tokens, the $T \times 2L \times C$ numbers of \cref{eq:size} at $b = 16$.
Reading the prompt and filling the cache is called the \emph{prefill}, and producing new tokens from it is called \emph{generation}.

\section{Method}
\label{sec:method}

A \emph{block} is a group of $n$ consecutive layers that share a latent.
The \emph{latent width} $r$ is the count of numbers stored per token and per layer, so that the latent of a block has $R = nr$ numbers.
The \emph{bit width} $b$ is the precision of each stored number.
The \emph{exact window} is the set of tokens that are kept uncompressed, here, the first 4 tokens of the context and the 64 most recent ones.

In the notation of \cref{eq:size}, the latents of a context take $T \times 2L \times r \times b$ bits.
They are thus smaller than the original 16-bit cache by the factor
\begin{equation}
c = \frac{C}{r} \times \frac{16}{b} ,
\label{eq:ratio}
\end{equation}
where the first factor is the reduction in width and the second the reduction in precision.
We call $c$ the \emph{nominal} compression, that is, the compression of the latents alone, and name our four configurations after it: \cfgi, \cfgii, \cfgiii{} and \cfgiv.
For example, on Llama-3.1-8B, where $C = 1024$, setting $r = 64$ and $b = 8$ in \cref{eq:ratio} gives $c = 16 \times 2 = 32$ (\cfgii), whereas $r = 32$ and $b = 4$ give $c = 32 \times 4 = 128$ (\cfgiv).

Every compression we report is the \emph{measured} one, which also counts the exact window and therefore depends on the length of the context.
For instance, the same configuration \cfgii{} has a measured compression of \sizeA{} on the prompts of LongBench, \bcII{} on the longer prompts of BrowseComp-Plus, and 32\by{} at a million tokens (\cref{tab:configs,app:size}).
The measured compression approaches the nominal one as the context grows, since the exact window has a fixed size.

\subsection{A Latent Shared by a Block of Layers}
\label{sec:latent}

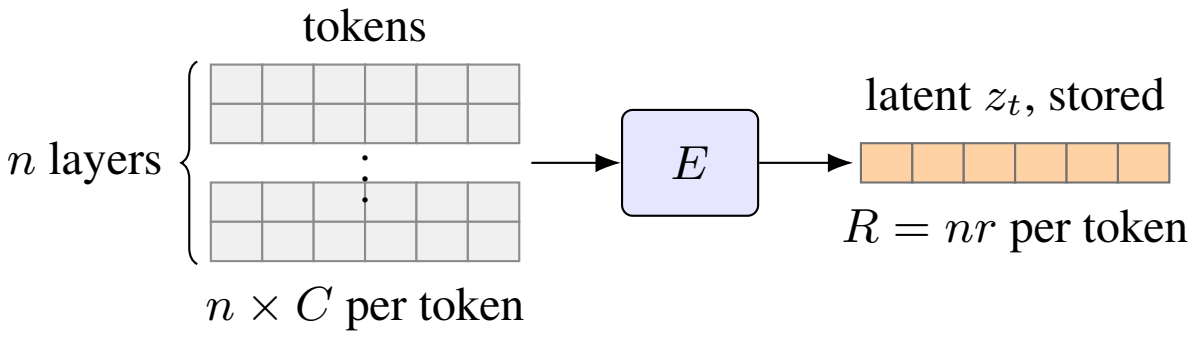
\begin{figure}[t]
\centering
\begin{tikzpicture}[font=\footnotesize, >=Latex, x=1mm, y=1mm,
  cell/.style={draw=black!45, fill=gray!12, minimum width=3.4mm, minimum height=2.6mm, inner sep=0pt},
  lat/.style={draw=black!55, fill=orange!35, minimum width=3.4mm, minimum height=2.6mm, inner sep=0pt},
  map/.style={draw, rounded corners=2pt, fill=blue!10, minimum width=9mm, minimum height=7mm, align=center}]
\foreach \r in {0,1,3,4} {\foreach \c in {0,...,5} {\node[cell] at (\c*3.4, -\r*2.6) {};}}
\node at (8.5, -2*2.6) {$\vdots$};
\draw[decorate, decoration={brace, amplitude=3pt, mirror}] (-2.6, 1.5) -- (-2.6, -4*2.6-1.5) node[midway, left=3pt, align=right] {$n$ layers};
\node[above] at (8.5, 1.6) {tokens};
\node[below] at (8.5, -4*2.6-1.8) {$n \times C$ per token};
\node[map] (E) at (30, -5.2) {$\E$};
\draw[->] (19.5, -5.2) -- (E.west);
\foreach \c in {0,...,5} {\node[lat] at (43+\c*3.4, -5.2) {};}
\draw[->] (E.east) -- (40.8, -5.2);
\node[above] at (51.5, -3.4) {latent $\lat_t$, stored};
\node[below] at (51.5, -7) {$R = nr$ per token};
\end{tikzpicture}
\caption{The keys of a block of $n$ layers are written by a linear encoder into a single latent per token.
Values have their own encoder and latent.
The latents are what gets stored.}
\label{fig:stored}
\end{figure}

One latent can serve several layers because the keys and values of neighboring layers are strongly redundant.
Such layers read nearly the same hidden state \citep{zhang2026bellowskv}, and their caches share principal directions \citep{chang2025xkv,staniszewski2025kvtc}.
To quantify this redundancy, we count the directions that a block of 16 layers needs jointly, as a fraction of those that its layers need one by one (\cref{app:structure}).
For the keys this fraction is 9 to 10\%, close to the $1/16 = 6.25\%$ of a fully shared set, whereas for the values it is 17 to 26\%.
That is, the keys of a block are almost fully shared, and the values less so.
A small shared latent can therefore exist, but these counts do not tell us which one preserves the behavior of the model; finding it is the task of healing (\cref{sec:healing}).

We divide the layers into blocks of $n$ and compress keys and values separately (\cref{fig:stored}).
Two choices precede the compression.
First, we compress the keys before the rotation $\rot_t$ is applied.
The rotation turns the vector by a different angle at every position, so rotated keys occupy more directions.
The keys of a layer need 3 to 4 times as many directions after the rotation as before it (\cref{app:structure}).
This agrees with earlier measurements \citep{sun2024shadowkv,krishnan2026tensor}, and other methods undo the rotation for the same reason \citep{chang2025xkv,staniszewski2025kvtc}.
Second, we leave the exact window uncompressed.
The first tokens of a context receive unusually large attention \citep{xiao2023sinks}, and the most recent ones matter most for the next token.

A token is compressed if it is outside the exact window.
Each layer's key and value are normalized with a fixed mean $\mu_\ell$ and scale $s_\ell$, $\xt_{\ell,t} = (x_{\ell,t} - \mu_\ell)/s_\ell$, where $x_{\ell,t}$ denotes either the key or the value of layer $\ell$ at position $t$.
Writing vectors as rows, we concatenate the block's layers and compute
\begin{equation}
\lat_t = Q\Big(\big[\xt_{\ell,t}\big]_{\ell \in \text{block}}\, \E\Big), \qquad
\xh_{\ell,t} = s_\ell\, \big(\lat_t\, \D\big)_\ell + \mu_\ell .
\label{eq:latent}
\end{equation}
The encoder $\E$ is an $nC \times R$ matrix and the decoder $\D$ an $R \times nC$ matrix.
$(\cdot)_\ell$ selects the $C$ entries of layer $\ell$, and $Q$ quantizes each coordinate to the bit width $b$: an 8-bit float, or a 4-bit or 2-bit integer.
Only $\lat_t$ is stored.
Our code stores 8-bit latents at one byte per number.
It holds 4-bit latents in 16-bit numbers and counts them at 4 bits, so the cache sizes of \cfgiii{} and \cfgiv{} (and of \cfgii{} on Qwen2.5-7B) are computed, not measured in memory.
The maps do not depend on the input and belong to the model like its weights; they take \mapsBytes{} for an 8-billion-parameter model.

The method works for any block size $n$, from one latent per layer ($n = 1$) to a single latent for the whole model ($n = L$).
We use $n = 16$ (\cref{sec:ablations} compares block sizes): for Llama-3.1-8B with $r = 64$, a token then stores 4{,}096 numbers where the original cache stores 65{,}536.

\textbf{Initialization.}
We run the model on a small set of calibration texts and stack the normalized vectors of a block, concatenated over its $n$ layers, as the rows of a matrix $X$.
The maps are initialized from the truncated singular value decomposition of $X^\top X$: the columns of $\E$ are its $R$ leading right singular vectors, and $\D = \E^\top$.
This pair minimizes the reconstruction error $\| X - X \E \D \|_F^2$ before quantization \citep{eckart1936approximation}; \cref{app:healing} describes how the remaining freedom in the choice of the two maps is treated in quantization and training.
Training-free methods use this closed-form solution as their final maps: KVTC applies the same PCA to all layers at once \citep{staniszewski2025kvtc}, \xkv{} computes the corresponding decomposition anew for each prompt \citep{chang2025xkv}, and \bellows{} derives it from the second moments of the hidden states \citep{zhang2026bellowskv}.

\subsection{Healing}
\label{sec:healing}

\begin{figure}[t]
\centering
\begin{tikzpicture}[font=\footnotesize, >=Latex, x=1mm, y=1mm,
  box/.style={draw, rounded corners=2pt, align=center, inner sep=3pt, minimum height=7mm},
  mdl/.style={box, fill=gray!12, minimum width=20mm}, map/.style={box, fill=blue!10, minimum width=13mm}]
\node[mdl] (T) at (22, 9) {model, original cache};
\node[mdl] (S) at (22, -9) {same model, frozen,\\rebuilt cache};
\node[map] (ED) at (-8, -9) {$\E$, $\D$};
\node[box, fill=green!10] (L) at (55, 0) {match logits,\\hidden states};
\draw[->] (ED) -- (S); \draw[->] (T.east) -| (L.north); \draw[->] (S.east) -| (L.south);
\draw[->, dashed] (L.west) -- (5, 0) -| (ED.north) node[pos=.25, above] {gradient};
\end{tikzpicture}
\caption{Healing.
The encoder and decoder are trained until the frozen model, reading the rebuilt cache, matches the output logits and hidden states it produces with the original cache.}
\label{fig:healing-diagram}
\end{figure}
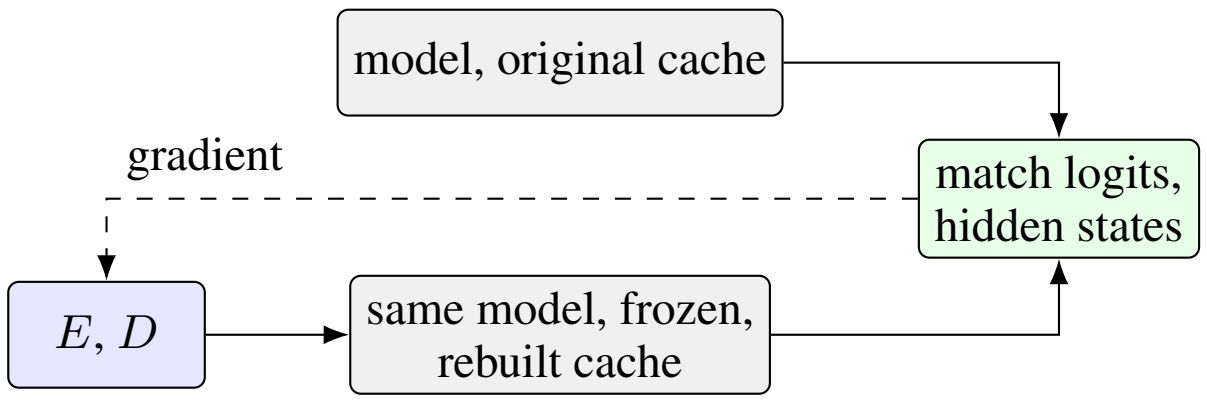

Minimizing the reconstruction error is local to a block and does not guarantee that the model's accuracy is preserved.
An error in a key passes through the softmax of \cref{eq:attention} and can move attention to the wrong token, whereas an error in a direction that no query uses is harmless.
To mitigate this error, we train the previously initialized encoder and decoder to reproduce the model's behavior, a step we call healing (\cref{fig:healing-diagram}).
Healing of this kind has been applied to the low-rank compression of model weights \citep{singh2024tensor,tomut2024compactifai,rausch2025fermigrad}; we apply the same idea to a different object, the cache, and train only the encoder and the decoder.

At every position $t$, the original model reads a training text and yields a next-token distribution $p_t$ and a hidden state $h_{\ell,t}$ from every layer.
A second pass reads the same text, but each position attends to the rebuilt keys and values $\xh$ from the latent.
This pass yields $p_t^{E,D}$ and $h_{\ell,t}^{E,D}$.
We minimize
\begin{equation}
\begin{aligned}
\mathcal{L}(\E, \D) ={}& \frac{1}{T}\sum_{t} \KL\big(p_t \,\big\|\, p_t^{E,D}\big) \\
&+ \frac{\lambda}{L\,|P|}\sum_{\ell}\sum_{t \in P}
\frac{\big\|h_{\ell,t}^{E,D} - h_{\ell,t}\big\|^2}{\big\|h_{\ell,t}\big\|^2} ,
\end{aligned}
\label{eq:loss}
\end{equation}
where $P$ is a random set of positions, resampled for every text.
The first term is the distillation loss \citep{hinton2015distilling} on the output logits, with the original model as teacher, and it is the main signal.
However, it sees an error only after the error has passed through all layers.
The second term therefore matches the hidden state after every layer \citep{romero2014fitnets}, which gives each block a direct signal.

Only $\E$ and $\D$ receive gradients, not the model's weights, so the healed maps can be added to a deployed model and removed again.
The forward pass uses the quantized latent, and the gradient passes through $Q$ unchanged \citep{bengio2013ste}.
We heal for 2{,}000 steps of Adam \citep{kingma2015adam} on books, encyclopedia articles and code.
Healing closes most of the gap that the starting maps leave: for \cfgii{} on Llama-3.1-8B the perplexity ratio to the original model on held-out books, encyclopedia articles and code falls from 1.33, 1.20 and 1.14 to 1.07, 1.05 and 1.04.

\textbf{Two healing recipes.}
The \emph{base recipe} heals on 2{,}048-token texts with the distillation term only and takes about ten minutes on a model of 7 to 8 billion parameters; we use it for \cfgi, \cfgii{} and \cfgiii{} on LongBench and BrowseComp-Plus.
The \emph{extended recipe} heals on 16{,}384-token sequences and adds the hidden-state term; it takes about two hours, and we use it for \cfgiv, for the tasks of KVTC and for contexts beyond 100{,}000 tokens.
Half of its sequences end with a synthetic look-up exercise, and the distillation term is counted a second time on the question and the answer (\cref{app:healing}).
Llama-3.1-70B and Qwen3-32B are the exception: they use the base recipe at every size, which takes about 70 and 35 minutes.
The additions of the extended recipe pay off at high compression and at long contexts (\cref{sec:ablations}); up to \cfgiii{} they raise the LongBench score of Qwen2.5-7B only (\cref{app:healing}).

\subsection{Inference on the Latents}
\label{sec:cache}

\begin{figure}[t]
\centering
\begin{tikzpicture}[font=\footnotesize, >=Latex, x=1mm, y=1mm,
  lat/.style={draw=black!55, fill=orange!35, minimum width=3.4mm, minimum height=2.6mm, inner sep=0pt},
  map/.style={draw, rounded corners=2pt, fill=blue!10, minimum width=8mm, minimum height=7mm, align=center},
  box/.style={draw=black!45, rounded corners=2pt, align=left, inner sep=3pt, fill=gray!12}]
\foreach \c in {0,...,4} {\node[lat] at (\c*3.4, 0) {};}
\node[above] at (6.8, 1.8) {latents $\lat_t$};
\node[below] at (6.8, -1.8) {$R = nr$ per token};
\node[map] (D) at (23.3, 0) {$\D$};
\draw[->] (15.9, 0) -- (D.west);
\node[box, anchor=west] (K) at (32.2, 7) {\textbf{keys:} $\D$, then RoPE, per layer;\\rebuilt, compared, discarded};
\node[box, anchor=west] (V) at (32.2, -7) {\textbf{values:} weights $a_t$ applied to $\lat_t$,\\then $\D$ once; never rebuilt};
\draw[->, rounded corners=1.5pt] ([yshift=1.2mm]D.east) -- ++(2, 0) |- (K.west);
\draw[->, rounded corners=1.5pt] ([yshift=-1.2mm]D.east) -- ++(2, 0) |- (V.west);
\end{tikzpicture}
\caption{How the latents are read during generation.
Both keys and values pass through the decoder $\D$.
The keys of a layer are rebuilt for the attention score and then discarded; values stay in latent form until the attention weights have been applied.}
\label{fig:read}
\end{figure}
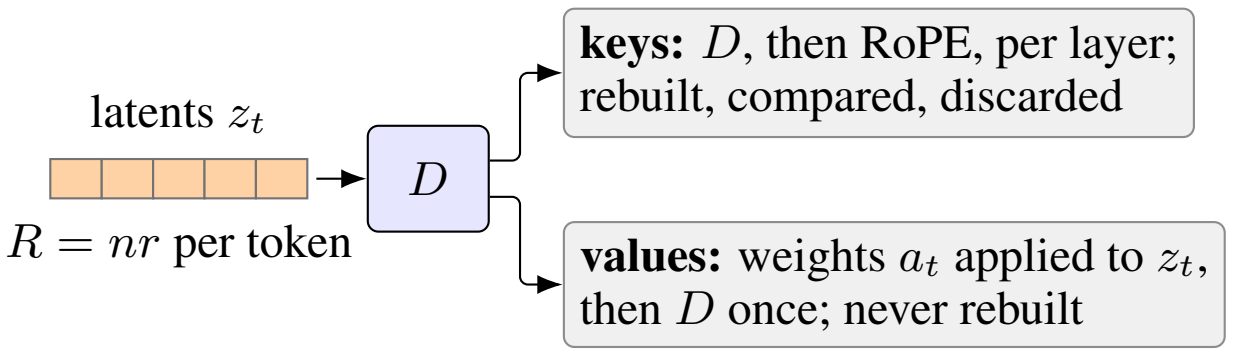

\textbf{Prefill.}
We do not keep a full cache in memory during the prefill or during generation.
Before quantization, the latent of \cref{eq:latent} is a sum of per-layer contributions, $\sum_{\ell} \xt_{\ell,t}\, \E_\ell$, where $\E_\ell$ is the part of $\E$ that multiplies layer $\ell$.
The model therefore reads the prompt in an ordinary forward pass with exact attention.
When a layer has computed its keys and values, they are added into the block's latents and discarded.
This matches healing, where the compressed keys and values of earlier tokens also come from an exact pass.

\begin{table*}[!t]
\caption{LongBench: score per task ($\times 100$), average, and share of the original score kept.
Each group opens with the original model, and its highest share kept is shaded.
\ours{} keeps the most on Llama-3.1-8B and Mistral-7B; on Qwen2.5-7B only \cfgi{} reaches the published figures of \bellows.
The rows ``\bellows, published'' are copied from its paper, as its published percentages multiplied by our original scores; its released code does not include these settings.
Tasks, in the order of the columns: Qasper, MultiFieldQA, NarrativeQA, HotpotQA, MuSiQue, 2WikiMQA, PassageRetrieval, GovReport, QMSum, LCC, RepoBench-P.}
\label{tab:longbench}
\centering\footnotesize
\setlength{\tabcolsep}{3.4pt}
\begin{tabular}{@{}l | r | ccccccccccc | c c@{}}
\toprule
\textbf{Model / Method} & \textbf{Comp.} & \textbf{Qsp} & \textbf{MFQ} & \textbf{NQA} & \textbf{HQA} & \textbf{MSQ} & \textbf{2Wk} & \textbf{PsR} & \textbf{Gov} & \textbf{QMS} & \textbf{LCC} & \textbf{RBP} & \textbf{Avg.} & \textbf{Kept (\%)} \\
\longbenchrows
\bottomrule
\end{tabular}
\tnote{Compression is measured on the prompts of LongBench.
\ours: base recipe, means over 3 healing seeds; \cfgiv{} uses the extended recipe (\cref{tab:recipes}).
$^{a}$\,Keys of the first layer left exact (75\% without).
$^{b}$\,Authors' evaluation code; nominal compression.
$^{c}$\,4-bit weights; base recipe at all sizes, 2 seeds.
$^{d}$\,The trained release brought to smaller sizes by us with its released script and then run; first training stage only (\cref{tab:bellows-sizes}).
The code of \bellows{} does not accept Qwen models, and that of \xkv{} has no prompt format for Mistral-7B.}
\end{table*}

\begin{figure*}[t]
\centering
\includegraphics{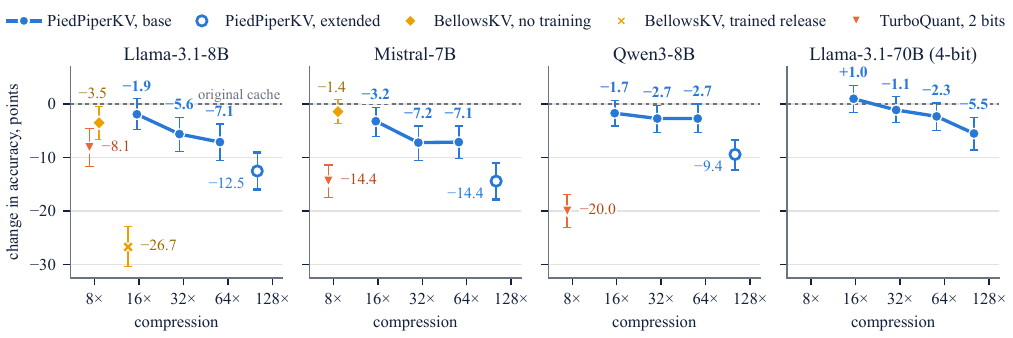}
\caption{BrowseComp-Plus (830 questions): change in accuracy against the original cache, in points, with 95\% intervals, at the compression measured on these prompts.
From \cfgii{} on, the small models lose 3 to 7 points; the baselines we could run lose more or stay at a much lower compression.
Filled circles: base recipe; open circles: \cfgiv, extended recipe.
The points of \bellows{} are measured against the original-cache run of its own code, and its trained release (cross) on shortened prompts (\cref{tab:browsecomp-baselines}).
Its released code runs on neither Qwen3-8B nor our 4-bit Llama-3.1-70B.}
\label{fig:browsecomp}
\end{figure*}

\textbf{Generation.}
At every step, each layer uses the key and value latents to compute the attention weights and its output (\cref{fig:read}).
We write $\lat^K_t$ and $\lat^V_t$ for the latents of the keys and of the values.
The attention weights are
\begin{equation}
a_t = \operatorname{softmax}_{t}\Big( \tfrac{1}{\sqrt{d_h}}\; q_{\ell,u} \cdot \rot_{t-u}\big((\lat^K_t\, \D)_\ell\big) \Big) ,
\label{eq:keys}
\end{equation}
where the softmax runs over the set $\mathcal{Z}$ of encoded tokens, those stored as latents, and the exact window together.
The rotation is applied after the decoder and depends on the distance $t - u$, which differs for every token, so the decoder cannot be applied once for all tokens.
The keys of each layer are therefore rebuilt from the latent at every step and then discarded.
This keeps memory low but is the main cost in time (\cref{sec:long}).
Values are never rebuilt.
Since the decoder is linear, it is applied once:
\begin{equation}
\sum_{t \in \mathcal{Z}} a_t\, \hat v_{\ell,t} \;=\; \Big(\big(\sum_{t \in \mathcal{Z}} a_t\, \lat^V_t\big)\, \D\Big)_\ell .
\label{eq:values}
\end{equation}
(For simplicity, both equations omit the scale $s_\ell$ and the mean $\mu_\ell$ of \cref{eq:latent}.)
The exact window is added with its own weights.
Generated tokens join the exact window, and the token that leaves the exact window is encoded.

\subsection{Correcting the Value Bias in Long Contexts}
\label{sec:bias}

In our experiments with long contexts, we observed that the error of the rebuilt values has two parts.
Most of it largely cancels when attention averages the values of many tokens.
A small part, however, is the same for every token of a context and survives the averaging.
We call this part the bias.
The bias can be measured while the cache is built, since the exact value of a token is still available when the token is encoded.
For each layer we store the mean error over the encoded tokens,
\begin{equation}
e_\ell = \frac{1}{|\mathcal{Z}|}\sum_{t \in \mathcal{Z}} \big(v_{\ell,t} - \hat v_{\ell,t}\big),
\label{eq:bias}
\end{equation}
which is computed during the prefill and updated as a running mean during generation.
We then add $\big(\sum_{t \in \mathcal{Z}} a_t\big)\, e_\ell$ to the output of \cref{eq:values}.
The mean can also be kept per stretch $j$ of the context, as $e_{\ell,j}$, in which case the added term is $\sum_j \big(\sum_{t \in j} a_t\big)\, e_{\ell,j}$.
With stretches of 65{,}536 tokens this costs \biasBytes{} at a million tokens.
The correction needs no training and adds at most 4\,ms per generation step.
It has no measurable effect up to 524{,}288 tokens and a clear one at one million and beyond (\cref{sec:long,app:bias}).

\section{Experiments}
\label{sec:experiments}

\subsection{Settings}
\label{sec:setup}

\begin{figure*}[t]
\centering
\includegraphics{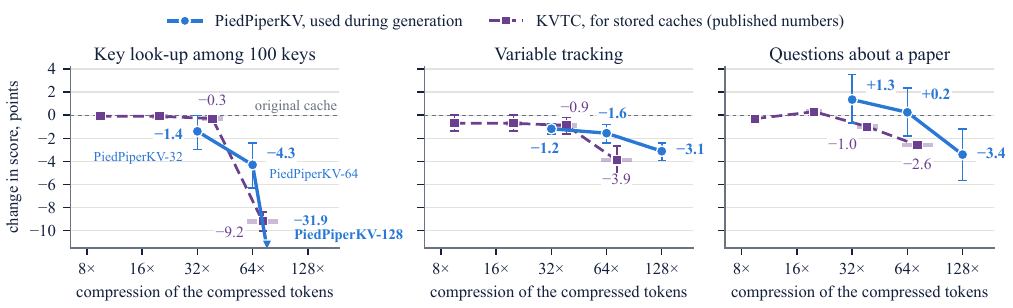}
\caption{The three tasks of KVTC on Llama-3.1-8B: change in score against the original cache, in points.
The two methods are level at 32\by, and \ours{} loses less at 64\by; with \cfgiv{} its key look-up collapses ($-31.9$, below the panel).
The axis is the compression as KVTC counts it, over the compressed tokens only; \cref{tab:kvtc} gives it with the exact window.
KVTC: published numbers, with a bar for the measured range of each setting.
\ours: mean of two healing seeds on 500 prompts per task, with 95\% intervals.}
\label{fig:kvtc}
\end{figure*}

\textbf{Models.}
We use Llama-3.1-8B-Instruct \citep{meta2024llama31}, Mistral-7B-Instruct \citep{jiang2023mistral} and Qwen2.5-7B-Instruct \citep{qwen2025qwen25}.
As a larger model we add Llama-3.1-70B, with weights quantized to 4 bits.
The choice of Qwen model on each benchmark follows the work we compare with.
On LongBench we use Qwen2.5-7B, the model on which \bellows{} reports its results and which the code of \xkv{} runs.
On BrowseComp-Plus we follow the protocol of \bellows, which uses Qwen3 models \citep{yang2025qwen3}.
There we run Qwen3-8B, which has the size of our other models, and Qwen3-32B, the model of its published result, next to Llama-3.1-8B, Mistral-7B and Llama-3.1-70B\@.
We also report LongBench for Qwen3-8B and Qwen3-32B, with their thinking mode switched off.

\textbf{Benchmarks.}
We evaluate on four benchmarks.
For \emph{LongBench} \citep{bai2024longbench} we use the 11 tasks of the \xkv{} evaluation, nine in English and two on code.
We keep the prompts of 4{,}000 to 32{,}000 tokens, about 2{,}000 per model, and score them with the evaluation code of \xkv.
\emph{BrowseComp-Plus} \citep{chen2025browsecompplus} has 830 questions, each of which needs facts from several retrieved documents.
The documents fill a 32{,}000-token prompt, and Qwen3-32B judges each answer with the grading prompt of the benchmark, with greedy generation.
The \emph{tasks of KVTC} \citep{staniszewski2025kvtc} are three tasks with prompts of 5{,}000 to 52{,}000 tokens, namely the look-up of one key among 100 key-value pairs \citep{liu2023lost}, variable tracking \citep{hsieh2024ruler} and question answering over a scientific paper \citep{dasigi2021qasper}.
We run 500 prompts of each task on Llama-3.1-8B.
\emph{Long-context retrieval} uses four synthetic tasks at up to two million tokens.
We run them on Llama-3.1-8B-UltraLong-1M and Llama-3.1-8B-UltraLong-2M, two versions of Llama-3.1-8B trained for such lengths \citep{xu2025ultralong}.

\textbf{Healing recipes.}
We chose both healing recipes on Llama-3.1-8B alone, and every other model runs them unchanged.
As set out in \cref{sec:healing}, we use the base recipe for \cfgi, \cfgii{} and \cfgiii{} on LongBench and BrowseComp-Plus, and the extended recipe for \cfgiv{} and for all runs on the tasks of KVTC and on long-context retrieval.

\textbf{Baselines.}
We run the released training-free code of \bellows{} \citep{zhang2026bellowskv} at 9\by{} and its trained release at 12\by, and we quote its published numbers at higher compression.
We run \xkv{} \citep{chang2025xkv} with the authors' code.
TurboQuant \citep{zandieh2025turboquant} has no official code, so we use our own implementation.
KVTC has no public code, so we run our cache on its three tasks with its settings and compare with the numbers of its paper.
\Cref{tab:baselines} states for each baseline number whether we ran it, with whose code, or copied it.

\textbf{Metrics.}
\emph{Score kept} is a method's task score as a percentage of the original model's score on the same samples, averaged over the 11 tasks.
\emph{Compression} is measured: the bytes of the original 16-bit cache divided by the bytes stored, including the exact window (\cref{app:size}).
The exact window is a larger share of a short prompt, so one configuration has a different compression on each benchmark.
We therefore name each configuration once, by the nominal compression of its latents alone (\cref{sec:method}), and quote the compression measured on the benchmark at hand; \cref{tab:configs} lists them.

\textbf{Seeds.}
On LongBench every cell is the mean of 3 healing seeds, or of 2 on Llama-3.1-70B and Qwen3-32B.
The tasks of KVTC use 2 seeds, and the long-context tasks one healing run.
On BrowseComp-Plus a cell is the mean of 3 healing seeds for \cfgi{} to \cfgiii{} on the three small models, and one healing run otherwise (\cref{tab:browsecomp-modes}).
Brackets give 95\% intervals over prompts and, where there are several, over seeds.
On LongBench an interval is about $\pm 2$ points per cell, and the standard deviation over seeds is at most 0.8.
Generation is greedy.

\begin{table}[t]
\caption{The four configurations and their measured compression on each benchmark, with the exact window counted.
A configuration is named by the compression of its latents alone.
Last row: healing runs behind each cell.}
\label{tab:configs}
\centering\footnotesize
\setlength{\tabcolsep}{1.5pt}
\begin{tabular}{@{}l | c c c c@{}}
\toprule
 & \textbf{LongBench} & \textbf{BrowseComp} & \textbf{KVTC} & \textbf{Retrieval} \\
\midrule
Prompt tokens & 4k--32k & 32k & 5k--52k & 1M, 2M \\
\midrule
\cfgi & 15\by & 15.5\by & -- & -- \\
\cfgii & 27\by & 30\by & 22\by & 32\by \\
\cfgiii & 47\by$^{a}$ & 57\by & 34\by & 64\by \\
\cfgiv & 74\by$^{a}$ & 101\by & 46\by & -- \\
\midrule
Healing runs & 3$^{b}$ & 1 to 3 & 2 & 1 \\
\bottomrule
\end{tabular}
\tnote{$^{a}$\,48\by{} and 76\by{} on Mistral-7B.
$^{b}$\,2 on Llama-3.1-70B and Qwen3-32B.
KVTC counts the compressed tokens only; by that count the three configurations are at 32\by, 64\by{} and 128\by{} (\cref{fig:kvtc}).}
\end{table}

\begin{table*}[t]
\caption{Retrieval over one and two million tokens (mean of four tasks).
Shaded: \ours{} with the value correction and the look-up exercises, the only rows whose loss interval contains zero.
Every compressed row runs on one GPU, where the original cache needs two and four.
\emph{Cache}: memory of the stored cache; \emph{Peak}: highest memory while the prompt is read.}
\label{tab:long}
\centering\small
\begin{tabular}{@{}l l | r r c | c l@{}}
\toprule
\textbf{Context} & \textbf{Method} & \textbf{Cache} & \textbf{Peak} & \textbf{GPUs} & \textbf{Score (\%)} & \textbf{Answer loss [95\%]} \\
\midrule
\textbf{1M tokens} & Original & 137\,GB & 164\,GB & 2 & 50.0 & \\
64 prompts & \bellows, no training, 9\by & 16\,GB & 65\,GB & 1 & 35.2 & $+0.27$ [$+0.16$, $+0.39$] \\
 & \cfgii, no correction & 4.3\,GB & 43\,GB & 1 & 35.4 & $+0.21$ [$+0.12$, $+0.30$] \\
 & \cfgii, healed without exercises & 4.3\,GB & 43\,GB & 1 & 43.9 & $+0.10$ [$+0.02$, $+0.17$] \\
\rowcolor{black!10} & \cfgii & 4.3\,GB & 43\,GB & 1 & \textbf{51.4} & $-0.02$ [$-0.09$, $+0.05$] \\
\rowcolor{black!10} & \cfgiii & 2.2\,GB & 52\,GB & 1 & \textbf{49.1} & $+0.01$ [$-0.08$, $+0.10$] \\
\midrule
\textbf{2M tokens} & Original & 262\,GB & 299\,GB & 4 & 47.9 & \\
16 prompts & \bellows, no training, 9\by & 30\,GB & 107\,GB & 1 & 28.1 & $+0.32$ [$+0.14$, $+0.51$] \\
\rowcolor{black!10} & \cfgii$^{a}$ & 8.2\,GB & 66\,GB & 1 & \textbf{49.0} & $-0.02$ [$-0.16$, $+0.10$] \\
\rowcolor{black!10} & \cfgiii$^{a}$ & 4.1\,GB & 85\,GB & 1 & \textbf{48.4} & $+0.07$ [$-0.07$, $+0.18$] \\
\bottomrule
\end{tabular}
\tnote{\cfgii{} and \cfgiii{} measure 32\by{} and 64\by{} at these lengths; the contexts have 1{,}048{,}576 and 2{,}000{,}000 tokens.
The correction of \cref{sec:bias} takes \biasBytes{} at 1M tokens.
\emph{Answer loss}: change in negative log-likelihood of the correct answer against the original cache; lower is better.
$^{a}$\,Healed with the extended recipe without its hidden-state term.}
\end{table*}

\subsection{Accuracy}
\label{sec:longbench}

\textbf{LongBench.}
Three conclusions follow from the scores in \cref{tab:longbench}.

First, our cache matches the accuracy of every baseline that we could run at several times its compression.
On the two models supported by the released \bellows{} code, \cfgii{} and \cfgiii{} keep as much of the score as its 9\by{} setting at three to five times the compression (\cref{tab:longbench}, shaded cells).
The trained \bellows{} release does not reach our compression: when converted with its own script to 22\by{} and 35\by, it keeps 7 and 14 points less than \cfgii{} and \cfgiii{} at 27\by{} and 47\by{} (\cref{tab:bellows-sizes}).
Quantization alone and \xkv{} lose accuracy at much lower compression: TurboQuant at 2 bits keeps 90\% to 97\% at 7\by, and \xkv{} keeps 83\% and 91\% at a nominal 16\by{} (\cref{fig:longbench}).
Both are more accurate on Llama-3.1-70B: in one run each, TurboQuant keeps 97.5\% at 7\by{} and our reimplementation of \xkv{} keeps 97.4\% at 15\by.

Second, for the settings that \bellows{} has published but not released (14\by, 18\by{} and 20\by), Llama-3.1-8B and Mistral-7B with \cfgiii{} at \sizeB{} keep at least as much of their score as published at 20\by, at more than twice the compression.
Averaged over the three models, \cfgii{} at \sizeA{} is level with the published figures (\keptAvgA{} against 97.8\%, 97.7\% and 97.4\%).
Qwen2.5-7B is below them with the base recipe; with the extended recipe, \cfgii{} keeps 97.3\% at \sizeA, above the published 97.0\% at 17\by{} and 96.8\% at 19\by, while \cfgiii{} remains below (\cref{tab:recipes}).

Third, the compression of \cfgiv{} is too high for two of the three models: Mistral-7B and Qwen2.5-7B lose about 5 and 10 points on average.
Llama-3.1-8B keeps its average but loses 10 and 17 points on passage retrieval and report summarization (\cref{tab:pertask}).
Three further models, Llama-3.1-70B, Qwen3-8B and Qwen3-32B, keep 98\% to 101\% on average at every compression tested (\cref{tab:pertask} for the two Qwen3 models).

\textbf{BrowseComp-Plus} is a harder long-context benchmark based on multi-document search.
Our cache loses accuracy on this benchmark (\cref{fig:browsecomp}).
\cfgi{} is level with the original cache on two of the three small models (Llama-3.1-8B, Mistral-7B and Qwen3-8B); from \cfgii{} on, they lose 3 to 7 points, and 9 to 14 with \cfgiv.
Llama-3.1-70B loses less, with no significant change up to \cfgiii{} and 5.5 points with \cfgiv.
The baselines we ran either lose more or remain at much lower compression.
TurboQuant at 2 bits loses 8 to 20 points at 7\by, and the training-free \bellows{} loses 3.5 at 8.6\by.
The trained release loses 27 points at 13.5\by, 22 more than \cfgi{} on identical prompts (\cref{tab:browsecomp-baselines}).
On Qwen3-32B, which the released \bellows{} code does not accept, its paper reports no loss at 15\by{} with the generated answer kept exact.
In that setting, \cfgi{} loses 0.8 points at 12\by{} and \cfgiii{} loses 1.8 at 28\by{} (both intervals contain zero), while \cfgii{} loses 3.7 at 19\by; with the answer compressed, as elsewhere in this paper, the losses are 5.5 to 8.2 points (\cref{tab:browsecomp-modes}).
Neither the extended recipe nor the value correction helps on this benchmark (\cref{app:healing}).
The 95\% interval of a cell is about $\pm 3$ points, so differences of that size should not be interpreted as effects.

\textbf{The tasks of KVTC.}
KVTC \citep{staniszewski2025kvtc} compresses caches for storage, with a transform related to ours (\cref{sec:latent}).
The two methods are matched by compression as counted in KVTC, which covers the compressed tokens only (\cref{app:kvtc}).
By that count our cache matches KVTC at 32\by{} (\cfgii) and loses less than half as much at 64\by{} (\cfgiii), although our latents are read during generation and KVTC restores the full cache first (\cref{fig:kvtc}).
With \cfgiv, a compression that KVTC does not report, key look-up fails with our cache.
For KVTC, only the published numbers are used; they come from the authors' own prompts and evaluation code, so the comparison is not paired.
KVTC needs no training, whereas our extended recipe heals with look-up exercises.
These exercises are generated from our healing texts and share the structure of two of the three tasks, but none of their data (\cref{app:healing}).

\subsection{Long Contexts and System Cost}
\label{sec:long}

\begin{table}[t]
\caption{Generation time and prefill memory on one GPU, for \cfgii.
\ours{} generates \slowdown{} slower than the original cache (bold ratio), and its prefill peaks at a third to a half of the original model's memory.}
\label{tab:speed}
\centering\footnotesize
\setlength{\tabcolsep}{2.8pt}
\begin{tabular}{@{}r | cc c | cc@{}}
\toprule
 & \multicolumn{3}{c|}{\textbf{ms per token}} & \multicolumn{2}{c}{\textbf{Peak memory (GB)}} \\
\textbf{Tokens} & Original & \ours & Ratio & Original & \ours \\
\midrule
4{,}096 & 17 & 33 & \textbf{1.9\by} & 1.6 & \textbf{0.5} \\
32{,}768 & 21 & 33 & \textbf{1.6\by} & 8.6 & \textbf{4.3} \\
126{,}976 & 21 & 44 & \textbf{2.1\by} & 24 & \textbf{9.3} \\
262{,}144 & 34 & 76 & \textbf{2.2\by} & 52 & \textbf{19} \\
524{,}288 & 60$^{a}$ & 140 & \textbf{2.3\by} & 131$^{a}$ & \textbf{38} \\
\bottomrule
\end{tabular}
\tnote{Llama-3.1-8B; the two longest contexts on Llama-3.1-8B-UltraLong-1M.
Medians over three or more jobs.
$^{a}$\,On two GPUs.
The peak is the sum of the two per-GPU peaks, an upper bound.}
\end{table}

\textbf{One and two million tokens.}
At one million tokens, \cfgii{} runs on one GPU, whereas the original cache needs two, and scores 51 on retrieval against 50 for the original (\cref{tab:long}).
The models are trained for such lengths, and the maps are healed for these models (\cref{app:healing}).
This score depends on two components: the value correction of \cref{sec:bias} and the look-up exercises used in healing.
Without the correction, the score falls to 35, level with the training-free \bellows; without the exercises, it falls to 44.
Only with both does the interval of the answer loss contain zero.
The exercises have the same format as the retrieval tasks, so part of their gain may come from that familiarity (\cref{app:healing}).
At two million tokens, with both components, the cache again matches the original (49 against 48).
Up to 524{,}288 tokens, the correction makes no measurable difference (\cref{tab:bias-short}), and we cannot yet explain why its effect appears abruptly beyond that length.

\textbf{Generation speed.}
Generation from the latents is \slowdown{} slower than from the original cache (\cref{tab:speed}, timed for \cfgii); the cost is the rebuilding of the keys (\cref{sec:cache}).
The timed code computes the same quantities as the code behind our accuracy results in a different order of floating-point operations, and tests check that the two agree at every step.
Blocks of 8 layers bring this to 1.7 times from 126{,}976 tokens on, against 2.1 to 2.3, and change nothing at shorter contexts.
Our accuracy results use blocks of 16.

\textbf{Memory.}
The stored cache consists of the latents and the exact window; the prefill needs more, because it holds the exact keys and values of a layer and its own working memory.
Its peak is still 2 to 3.4 times lower than with the original cache up to 524{,}288 tokens, and about a quarter of it at a million (\cref{tab:long,tab:speed}).

\section{Ablations}
\label{sec:ablations}

We ablate the extended recipe on Llama-3.1-8B on LongBench at \sizeA, \sizeB{} and \sizeC{} (\cfgii{} to \cfgiv); \cref{app:ablations} has the tables.

\textbf{(1) Healing matters more as the latent shrinks.}
Without healing, the closed-form maps keep 2.0, 2.5 and 7.5 points less of the LongBench score at \sizeA, \sizeB{} and \sizeC.
The loss is concentrated in summarization and story question answering, and the perplexity ratio to the original model rises from 1.08 to 1.21 at \sizeB.

\textbf{(2) Sharing a latent across layers is worth 8 points at equal bytes.}
A latent per layer loses 8.9 points at \sizeA, 8.2 at \sizeB{} and 22.4 at \sizeC; blocks of 4 layers lose 1.7, 0.8 and 6.5.
Blocks of 8 and 32 layers score 1.6 and 2.2 points above blocks of 16 at \sizeB{} on the one seed we ran, and for blocks of 32 the interval excludes zero ([$+0.9$, $+3.6$]).
Perplexity improves monotonically with the block size.
We keep blocks of 16: larger blocks make each rebuilt key more expensive, and the gain of blocks of 8 rests on one seed.

\textbf{(3) The hidden-state loss helps only at high compression.}
Removing it changes nothing measurable up to \sizeB{} and costs 2.0 points at \sizeC.

\textbf{(4) At high compression, four bits per number is the best trade between width and precision.}
At the bytes per token of \cfgiii{} and \cfgiv, we traded the width of the latent against the bits per number (\cref{tab:tradeoff}).
Both directions away from 4 bits lose accuracy: 2-bit latents of twice the width lose 2 to 3 points, and at \sizeC{} 8-bit latents of half the width lose 5 points.
The loss at 2 bits comes from the uniform quantizer: with TurboQuant as the quantizer inside healing, 2 bits match 4 bits.
Quantizing inside the healing loop shows no gain over quantizing afterwards at either compression.
We did not vary \cfgi{} and \cfgii, which store 8-bit numbers on Llama-3.1-8B and Mistral-7B.

\textbf{(5) The look-up exercises matter only at long contexts.}
On LongBench they make no difference: without them the score at \sizeC{} changes by $+0.4$ points [$-0.9$, $+1.6$] over three seeds.
On BrowseComp-Plus they cost Qwen3-8B about two points (\cref{app:healing}).
At one million tokens they are needed: without them the retrieval score of \cfgii{} with the value correction falls from 51.4 to 43.9, a difference of $-7.6$ points [$-14.8$, $-1.2$], most of it on variable tracking (\cref{sec:long}).

\textbf{The latent can be smaller than the cache seems to need.}
By the count of \cref{sec:latent}, the values of a block of Llama-3.1-8B need 849 directions on a 4{,}096-token text (\cref{app:structure}).
The value latent of \cfgiv{} holds only 512 numbers per block, and the model still keeps 98\% of its score on average.
Conversely, the closed-form maps, which reconstruct the cache best, lose 2.0 to 7.5 points before healing.
How well a latent reconstructs the cache therefore says little about how well the model works with it.
\bellows{} keeps a latent of width $C$ for up to 4 layers and states that the dimension of the shared representation ``cannot be reduced without a large loss of accuracy'', which it tests on the construction of \xkv{} \citep{zhang2026bellowskv}.
With trained maps, a latent of width $C$ is enough for 16 layers on Llama-3.1-8B and Mistral-7B (\cfgii{} and \cfgiii), and half that width costs Mistral-7B about 5 points (\cfgiv).

\section{Limitations}
\label{sec:limits}

Generation is \slowdown{} slower than with the original cache, because every step rebuilds the keys of all layers before RoPE can be applied.
We report memory and time per token, not the throughput of a serving system; whether the memory saved outweighs the slower generation depends on the workload.
\bellows{} does not pay this cost at its compression: its paper reports generation at 0.995 times the speed of the original cache at 14\by.
Its trained release avoids the rebuilding by storing part of each key in rotated form and dropping the remaining position information.
According to its authors, it also generates as fast as the original cache; we timed neither.
The main open question is whether, at our compression, keys can be compared with the query inside the latent, that is, without being rebuilt.

Beyond speed, accuracy has four known gaps.
First, on Qwen2.5-7B, \cfgii{} and \cfgiii{} with the base recipe remain below the figures that \bellows{} reports for that model.
Second, BrowseComp-Plus loses accuracy on the small models from \cfgii{} on, on Mistral-7B already with \cfgi, and on Qwen3-32B by 5.5 to 8.2 points unless the generated answer is kept exact (\cref{fig:browsecomp,tab:browsecomp-modes}).
Third, the look-up of one key among 100 near-duplicates fails with \cfgiv{} (\cref{fig:kvtc}).
Fourth, all our results compress the cache after the whole prompt has been read.
When the cache is instead compressed while the prompt streams in, later text is read against keys and values that are already compressed.
In this mode \cfgii{} keeps 96.0\% of the LongBench score on Llama-3.1-8B, where the same maps keep 98.3\% in one pass.
The difference rests on one healing seed, and its interval includes zero ($-2.3$ [$-4.8$, $+0.4$]).

The maps must be trained for each model, a cost that a training-free method avoids.
Our long-context results rest on a single healing run and on synthetic tasks with 64 and 16 prompts.
The extended recipe also uses the format of these tasks for its look-up exercises (\cref{app:healing}), so the tasks are not independent of healing.

\section{Conclusion}
\label{sec:conclusion}

The keys and values of a block of 16 consecutive layers can be written into a single small latent per token and read back with linear maps, provided the maps are trained on the model's own behavior.
The resulting cache is \sizeA{} to \sizeB{} smaller at \keptAvgA{} to \keptAvgB{} of the original LongBench score on average over three models, and contexts of one and two million tokens fit on a single GPU.
Two costs remain: generation is \slowdown{} slower, and multi-document search loses accuracy at 30\by{} compression and above.
Speed is our main direction for future work.

\section*{Impact Statement}
This paper presents work whose goal is to reduce the memory that language models need to read long texts.
Lower memory use makes long-context inference cheaper and available on smaller hardware.
We see no societal consequence of this work that needs to be singled out here beyond those of language models in general.

\bibliography{references}
\bibliographystyle{icml2026}

\newpage
\appendix
\onecolumn
\renewcommand{\topfraction}{0.9}
\renewcommand{\bottomfraction}{0.9}
\renewcommand{\textfraction}{0.08}
\renewcommand{\floatpagefraction}{0.85}
\setcounter{topnumber}{3}
\setcounter{bottomnumber}{3}
\setcounter{totalnumber}{6}
\section{Details of Healing}
\label{app:healing}

\paragraph{Starting maps.}
The mean $\mu_\ell$ and scale $s_\ell$ of every layer and the principal directions of every block are computed from 30 texts of 2{,}048 tokens: ten from books, ten from encyclopedia articles and ten from program code.
The first four tokens of each text are left out, since they stay exact in the cache.
The scale of each latent coordinate, which the quantizer divides by, is its root mean square on the same texts.
This scale changes what is rounded and leaves the rebuilt keys and values of the unquantized latent as they were.

\paragraph{Training texts.}
Healing uses 240 sequences of 16{,}384 tokens, 80 each from three sources: books of the PG-19 test set (the odd-numbered books; the even-numbered ones are held out), articles of WikiText-103 (training split), and Python files of the codeparrot-clean validation set.
Half of the sequences, 120, are turned into look-up exercises of three kinds, in turn: several key-value sentences placed at random depths with one key asked for; one key with several values to be listed; and a chain of variable assignments whose final value is asked for.
The question and its answer are appended to the text.
No fact to be looked up is placed in the last 64 tokens before the question, which stay exact in the cache.
The benchmarks we evaluate on share no text with these sources: LongBench and BrowseComp-Plus use other documents, the tasks of KVTC use random identifiers, the filler sentences of their own generator and scientific papers, and the long-context retrieval tasks draw their filler text from the held-out books.

\paragraph{The exercises and the long-context tasks.}
The long-context retrieval tasks of \cref{tab:long} share their format with the exercises.
Multi-key retrieval, multi-value retrieval and variable tracking are built by the same generators as the three kinds of exercise, and the single-key task is the multi-key exercise with one key.
Only the filler text, the keys and numbers drawn, and the length differ: 16{,}384 tokens in healing, one and two million in the evaluation.
Without the exercises the score of \cfgii{} at one million tokens falls from 51.4 to 43.9 (\cref{tab:long}), and the negative log-likelihood of the correct answer is higher by 0.11 [0.06, 0.17].
Variable tracking loses most, 8.3 against 29.2 where the original cache scores 31.2; multi-key retrieval scores 31.2 against 43.8 (original 37.5), and multi-value retrieval and the single-key task are unchanged within their intervals.
Without the value correction the two scores are equal (34.8 and 35.4), and the log-likelihood is worse by 0.10 [0.03, 0.18].
The exercises thus improve the likelihood of the answer in both cases, and the score only together with the correction.

\paragraph{Loss.}
The Kullback-Leibler term of \cref{eq:loss} runs over all positions from the 16th on.
For a sequence that ends with a look-up exercise, the extended recipe adds a third term to \cref{eq:loss},
\begin{equation}
\frac{1}{|A|}\sum_{t \in A} \KL\big(p_t \,\big\|\, p_t^{E,D}\big) ,
\label{eq:lookup}
\end{equation}
where $A$ holds the positions of the question and its answer.
It repeats the first term on these few positions, which would otherwise weigh almost nothing among the 16{,}384 of the sequence.
The hidden-state term uses 512 positions drawn anew for every sequence, the same in the original and in the compressed pass, and $\lambda = 10$.
During the compressed pass, a position attends to the rebuilt keys and values of the tokens that are at least one chunk of 16 tokens before it and to the exact keys and values of its own chunk.

\paragraph{Optimizer.}
Adam, with a learning rate for each matrix of $2\times10^{-3}$ times the mean absolute value of its entries at the start, a cosine decay to 10\% of the start, 2{,}000 steps and one sequence per step.
The learning rate is set relative to each matrix's own scale for a reason: when two factors of different scales share one learning rate, the larger one dominates the updates and training becomes unstable, and \citet{rausch2025fermigrad} rebalance the factors before retraining for this reason.
With the relative rate, $\E$ and $\D$ move at the same relative speed however the scale of the latent is divided between them, and starting maps that split the variance of the latent between $\E$ and $\D$ in two other ways gave the same result in our tests.
For sequences longer than 4{,}096 tokens the layers are recomputed during the backward pass to save memory; the gradient is the same.
A healing seed sets the order of the sequences, the sampled positions and the look-up exercises; the texts and the starting maps are the same for every seed.

\paragraph{The base recipe.}
The paragraphs above describe the extended recipe.
The base recipe heals on 900 texts of 2{,}048 tokens, 300 from each of the three sources, with no look-up exercises and without the hidden-state term; the optimizer and the number of steps are the same.
It takes about ten minutes on the models of 7 to 8 billion parameters, about 35 minutes on Qwen3-32B and about 70 minutes on Llama-3.1-70B.

\Cref{tab:recipes} compares the two recipes on LongBench.
The main text reports the base recipe with \cfgii{} and \cfgiii, since it is twelve times cheaper and still ahead of every baseline we ran on each model.
Only Qwen2.5-7B gains from the extended recipe at these sizes: with the base recipe it stays below the figures that \bellows{} publishes for that model (97.3\% at 13\by{} and 96.8\% at 19\by), which the extended recipe matches at \sizeA.
With \cfgiv{} the extended recipe is better on two of the three models and level on the third, which is why \cfgiv{} uses it.
On Llama-3.1-70B the base recipe keeps 98.6\% [96.9, 100.6] with \cfgiv{} at \sizeC{} (two seeds); the extended recipe was not run at this size on that model, so \cref{tab:longbench} lists this row with the base recipe.
At 15\by{} the two recipes are level on all three models: the base recipe keeps 100.5\%, 99.0\% and 97.9\% on Llama-3.1-8B, Mistral-7B and Qwen2.5-7B against 100.0\%, 99.1\% and 98.4\% (differences $+0.5$ [$-0.6$, $+1.5$], $-0.1$ [$-1.3$, $+1.1$] and $-0.5$ [$-1.6$, $+0.7$]).
On Llama-3.1-70B the extended recipe keeps 98.9\% [97.4, 100.4] at \sizeB{} (one seed), against 99.2\% with the base recipe.
The look-up exercises are not what Qwen2.5-7B gains from: the extended recipe without them keeps 97.6\% at \sizeA{} and 96.3\% at \sizeB{} (one seed), level with the extended recipe of the same seed ($0.0$ [$-1.2$, $+1.3$] and $+0.5$ [$-0.8$, $+1.8$]) and 1.9 and 2.7 points above the base recipe, beyond the interval.
The hidden-state term alone recovers about half of the gap: added to the base recipe, it gives 96.6\% and 94.9\% (one seed), $+0.9$ [$-0.3$, $+2.1$] and $+1.3$ [$0.0$, $+2.6$] over the base recipe.
The long training texts supply the rest.

\begin{table}[!htbp]
\caption{The two healing recipes on LongBench: score kept (\%).
Base recipe: mean of three healing seeds, with the seeds in parentheses.
The last column is the paired difference with its 95\% interval; bold rows differ beyond the interval.}
\label{tab:recipes}
\centering\small
\begin{tabular}{@{}l c | c | c | c@{}}
\toprule
\textbf{Model} & \textbf{Compr.} & \textbf{Base recipe} & \textbf{Extended recipe} & \textbf{Base minus extended} \\
\midrule
Llama-3.1-8B & 27\by & 98.7 (98.3, 99.3, 98.5) & 99.1 & $-0.4$ [$-1.9$, $+1.1$] \\
 & 47\by & 98.9 (98.9, 99.3, 98.5) & 98.6 & $+0.3$ [$-1.4$, $+2.0$] \\
 & \textbf{74\by} & 96.5 (96.4, 96.3, 96.7) & 98.2 & $\mathbf{-1.8}$ [$-3.6$, $-0.1$] \\
\midrule
Mistral-7B & 27\by & 98.6 (98.6, 98.4, 98.7) & 97.7 & $+0.9$ [$-0.1$, $+1.8$] \\
 & 48\by & 98.3 (98.8, 98.2, 98.0) & 97.5 & $+0.9$ [$-0.3$, $+2.2$] \\
 & 76\by & 95.0 (94.9, 94.5, 95.5) & 94.5 & $+0.5$ [$-1.1$, $+1.9$] \\
\midrule
\textbf{Qwen2.5-7B} & \textbf{27\by} & 95.7 (95.5, 96.0, 95.5) & 97.3 & $\mathbf{-1.6}$ [$-2.7$, $-0.4$] \\
 & \textbf{47\by} & 93.6 (93.6, 93.3, 94.0) & 95.6 & $\mathbf{-2.0}$ [$-3.3$, $-0.7$] \\
 & \textbf{74\by} & 87.5 (87.7, 87.5, 87.3) & 90.3 & $\mathbf{-2.8}$ [$-4.6$, $-1.1$] \\
\midrule
Mean of the three & 27\by & 97.7 & 98.0 & \\
 & 47\by & 96.9 & 97.2 & \\
 & 74\by & 93.0 & 94.3 & \\
\bottomrule
\end{tabular}
\end{table}

On BrowseComp-Plus the extended recipe does not help: it is level with the base recipe on Mistral-7B and Llama-3.1-8B and 3 to 4 points worse on Qwen3-8B.
The look-up exercises account for that difference: without them the extended recipe loses 3.5 points with \cfgii{} [$-5.9$, $-1.1$], level with the base recipe.
The value correction of \cref{sec:bias} recovers 0.5 to 2 points in each of the eight cells we measured, but no single gain is significant.
The two benchmarks therefore pull in opposite directions on the Qwen models: the extended recipe helps Qwen2.5-7B on LongBench, and its look-up exercises cost Qwen3-8B about two points on BrowseComp-Plus.

\paragraph{Positions beyond the trained length.}
The models of \cref{sec:long} are healed with the positions of each training sequence spread over the target length of one or two million \citep{zhu2024pose}: the 16{,}384 tokens keep their order but are given increasing positions with random gaps, in the original pass and in the compressed pass alike, so that the maps see rotations for distances up to the target length.

\paragraph{Cost and convergence.}
With the extended recipe, healing takes 1.6 to 2.2 hours on one GPU for the four models of 7 to 8 billion parameters and 12.5 hours for Llama-3.1-70B.
On six held-out texts, most of the gain in perplexity comes in the first 200 steps, and the curve is flat by step 2{,}000.

\section{Compression Accounting}
\label{app:size}

\Cref{tab:size} lists what each configuration stores.
The nominal compression $c$ of \cref{eq:ratio} counts the latents only.
The measured compression also counts the 68 exact tokens (the first 4 and the last 64) in 16-bit numbers, so it depends on the length of the text: for a text of $T$ tokens and nominal compression $c$ it is $T / ((T - 68)/c + 68)$.
It is well below nominal for short prompts and approaches it for long ones.
The LongBench column is measured over the prompts of that benchmark, as total bytes of the original cache over total bytes stored.
The prompts of BrowseComp-Plus have about 32{,}700 tokens, so the 32k column applies to them, and the 1M column applies to \cref{tab:long}.

\begin{table}[!htbp]
\caption{The four configurations: numbers stored per layer and per token for keys and for values ($R/n$), bits per number, nominal and measured compression, and the size of the maps.
Qwen2.5-7B has keys and values half as wide (512 numbers against 1{,}024), so it stores half the count for the same compression.}
\label{tab:size}
\centering\small
\setlength{\tabcolsep}{4.5pt}
\begin{tabular}{@{}l l cc r rrrr r r@{}}
\toprule
 & & & & & \multicolumn{4}{c}{Measured, by length of the text} & & \\
\cmidrule(lr){6-9}
Model & Name & $R/n$ & Bits & Nominal & 8k & 32k & 128k & 1M & LongBench & Maps \\
\midrule
Llama-3.1-8B, Mistral-7B & \cfgi & 128 & 8 & 16\by & 14.2 & 15.5 & 15.9 & 16.0 & 14.7, 14.8 & 537\,MB \\
 & \cfgii & 64 & 8 & 32\by & 25.4 & 30.1 & 31.5 & 31.9 & 27.1, 27.5 & 268\,MB \\
 & \cfgiii & 64 & 4 & 64\by & 42.0 & 56.6 & 61.9 & 63.7 & 46.8, 47.9 & 268\,MB \\
 & \cfgiv & 32 & 4 & 128\by & 62.3 & 101.3 & 120.2 & 127.0 & 73.6, 76.3 & 134\,MB \\
\addlinespace[3pt]
Qwen2.5-7B & \cfgi & 64 & 8 & 16\by & 14.2 & 15.5 & 15.9 & 16.0 & 14.7 & 105\,MB \\
 & \cfgii & 64 & 4 & 32\by & 25.4 & 30.1 & 31.5 & 31.9 & 27.2 & 105\,MB \\
 & \cfgiii & 32 & 4 & 64\by & 42.0 & 56.6 & 61.9 & 63.7 & 47.1 & 52\,MB \\
 & \cfgiv & 16 & 4 & 128\by & 62.3 & 101.3 & 120.2 & 127.0 & 74.2 & 26\,MB \\
\bottomrule
\end{tabular}
\end{table}

\paragraph{The maps.}
For each block and for keys and values separately there is an encoder of $nC \times R$ numbers and a decoder of $R \times nC$.
For Llama-3.1-8B with two blocks of 16 layers and $R = 1024$ this is $2 \cdot 2 \cdot 2 \cdot 16{,}384 \cdot 1{,}024$ numbers, 268\,MB in 16-bit numbers; Llama-3.1-70B, with five blocks, has 671\,MB.
The maps are stored once per model and are not counted in the compression of a text, as in \bellows.

\paragraph{The correction.}
One mean error is $C$ numbers per layer, 66\,kB for a model of 32 layers in 16-bit numbers.
With one mean per stretch of 65{,}536 tokens a text of 1{,}048{,}576 tokens stores 16 of them, 1.0\,MB; with stretches of 8{,}192 tokens it stores 128, 8.4\,MB.

\section{Sources of the Baseline Results}
\label{app:baselines}
\Cref{tab:baselines} states for every baseline number whether we ran the method, with whose code, or copied the number.

\begin{table}[!htbp]
\caption{Source of every baseline number in the paper.}
\label{tab:baselines}
\centering\small
\begin{tabular}{@{}>{\raggedright\arraybackslash}p{0.24\linewidth}>{\raggedright\arraybackslash}p{0.27\linewidth}>{\raggedright\arraybackslash}p{0.42\linewidth}@{}}
\toprule
Number & Source & Notes \\
\midrule
TurboQuant on LongBench & run by us, our implementation & no official code; quantizes keys after the rotation and values, per head \\
\addlinespace[2pt]
TurboQuant on BrowseComp-Plus & run by us, our implementation & 2 bits, 7.4\by{} with the exact window; the three 8-billion-parameter models, with our prompts, judge and answer limit \\
\addlinespace[2pt]
\bellows{} trained release on BrowseComp-Plus & run by us, released maps and code v0.2 & Llama-3.1-8B, 13.5\by; prompts shortened to 31{,}700 tokens, so that prompt and answer stay within the 32{,}768 tokens at which its parameters were fitted; change against the original-cache run of its own code \\
\addlinespace[2pt]
\xkv{} on LongBench & run by us, authors' code and evaluation code & compression as set in the code (nominal); no prompt format for Mistral-7B \\
\addlinespace[2pt]
\bellows{} at 9\by & run by us, released code v0.1 & Llama-3.1-8B and Mistral-7B; the code accepts Llama and Mistral models only and requires 16-bit weights \\
\addlinespace[2pt]
\bellows{} at 14\by, 18\by{} and 20\by & copied from Table 1 of its paper & 13\by, 17\by{} and 19\by{} on Qwen2.5-7B; same tasks, prompt lengths and evaluation code as our runs; not reproducible from the released code \\
\addlinespace[2pt]
\bellows{} on BrowseComp-Plus with Qwen3-32B & copied from Table 2 of its paper & 7.4\by{} and 14.6\by, generated answer exact; change against its own original-cache run (85.5\%, ours 83.6\%); the released code does not run this model \\
\addlinespace[2pt]
\bellows{} trained release at smaller sizes & converted and run by us, released script and code v0.2 & Llama-3.1-8B; first training stage only; see \cref{tab:bellows-sizes} \\
\addlinespace[2pt]
\bellows{} trained release & run by us, released maps and code v0.2 & Llama-3.1-8B; its documentation gives 95.3\% where we measure 95.5\% \\
\addlinespace[2pt]
\bellows{} at one and two million tokens & run by us, released training-free code fed by our reading of the prompt & the trained release is not reported there: it provides parameters for Llama-3.1-8B, evaluated at 32{,}000 tokens, and none for the long-context models \\
\addlinespace[2pt]
KVTC & copied from its paper (\cref{tab:kvtc}) & compresses caches for storage; no code available to us \\
\bottomrule
\end{tabular}
\end{table}

\Cref{tab:bellows} compares our design with the two forms of \bellows, which is the method closest to ours.
The training-free form is the published method (arXiv, 26 October 2026; code v0.1, 2 November 2026).
The trained release exists as code only (v0.2, 24 November 2026).

\begin{table}[!htbp]
\caption{Design of our method next to the two forms of \bellows.}
\label{tab:bellows}
\centering\small
\begin{tabular}{@{}l | l | l | l@{}}
\toprule
 & \textbf{\bellows{} (paper)} & \textbf{\bellows{} (trained release)} & \textbf{\ours} \\
\midrule
Layers per latent & 2 to 4 & 2 & any $n$; 16 used \\
Maps & closed form & trained & trained \\
Training signal & none & attention outputs, then logits & logits and hidden states \\
Keys at generation & rebuilt & not rebuilt; part of the position dropped & rebuilt \\
Generation speed & 0.995 of the original (its paper) & as the original (its authors) & \slowdown{} slower (measured) \\
\bottomrule
\end{tabular}
\end{table}

\paragraph{The trained release at higher compression.}
The trained release ships one size, a record of 512 numbers of content and 64 rotated numbers per token for each pair of layers.
To compare at equal size we converted Llama-3.1-8B ourselves with its released conversion script and unmodified code, at two smaller sizes and with two record shapes each (\cref{tab:bellows-sizes}).
Three limits apply.
The conversions are ours, at settings that the release does not ship.
They use the first training stage only (a closed-form start and block-wise distillation of the attention output); the second stage, which trains on the model's output, needs the serving engine of the release and did not run in our setup, and at the released size it adds 1.7 points in our run.
And the released runtime accepts records for pairs of layers only, so the smaller sizes are reached with a narrower record and not with more layers per record.
The weakest task at both sizes is report summarization, at 71\% and 56\% for the better shape.
On BrowseComp-Plus the conversion with the record of 256 + 32 numbers loses 38.3 points (\cref{tab:browsecomp-baselines}).

\begin{table}[!htbp]
\caption{The trained release of \bellows{} at higher compression, and \ours{} (shaded), on LongBench with Llama-3.1-8B: share of the original score kept (\%), with 95\% intervals.
\emph{Released}: its released parameters; \emph{our conversion}: its released script, first training stage only.
\emph{Record}: content and rotated numbers per token for a pair of layers.
Compression is measured with the exact window of each method.}
\label{tab:bellows-sizes}
\centering\small
\begin{tabular}{@{}l l | c | c@{}}
\toprule
\textbf{Method} & \textbf{Record} & \textbf{Compression} & \textbf{Kept (\%)} \\
\midrule
\bellows, released, first stage & 512 + 64 & 12\by & 93.8 \\
\bellows, released, both stages & 512 + 64 & 12\by & 95.5 \\
\midrule
\bellows, our conversion & 256 + 32 & 22\by & 91.9 [90.1, 93.8] \\
 & 224 + 64 & 22\by & 89.6 [87.6, 91.7] \\
\rowcolor{black!10}\cfgii & & 27\by & \textbf{98.7} [97.0, 100.5] \\
\midrule
\bellows, our conversion & 128 + 16 & 35\by & 85.2 [83.2, 87.3] \\
 & 80 + 64 & 35\by & 71.0 [68.6, 73.4] \\
\rowcolor{black!10}\cfgiii & & 47\by & \textbf{98.9} [97.2, 100.7] \\
\bottomrule
\end{tabular}
\end{table}

\begin{table}[!htbp]
\caption{Baselines on BrowseComp-Plus with Llama-3.1-8B, and \ours{} (shaded): change in accuracy against the original cache, in points, with 95\% intervals.
Each row of \bellows{} is measured against the original-cache run of its own code.
The shortened prompts have 31{,}700 tokens, so that prompt and answer stay within the 32{,}768 tokens at which the released parameters of \bellows{} were fitted.}
\label{tab:browsecomp-baselines}
\centering\small
\begin{tabular}{@{}l l | c | c@{}}
\toprule
\textbf{Method} & \textbf{Prompts} & \textbf{Compression} & \textbf{Change (points)} \\
\midrule
TurboQuant, 2 bits & full & 7.4\by & $-8.1$ [$-11.6$, $-4.6$] \\
\bellows, no training & full & 8.6\by & $-3.5$ [$-6.6$, $-0.4$] \\
\bellows, trained release & full & 13.5\by & $-26.1$ [$-29.6$, $-22.5$] \\
\bellows, trained release & shortened & 13.5\by & $-26.7$ [$-30.3$, $-22.9$] \\
\quad with the answer kept exact & shortened & 9.7\by & $-24.6$ [$-28.5$, $-20.9$] \\
\bellows, extrapolated (256 + 32), answer kept exact & shortened & 14\by & $-38.3$ [$-42.1$, $-34.5$] \\
\midrule
\rowcolor{black!10}\cfgi & full & 15.5\by & $\mathbf{-1.9}$ [$-4.8$, $+1.0$] \\
\rowcolor{black!10}\cfgi & shortened & 15.5\by & $\mathbf{-4.3}$ [$-7.5$, $-1.1$] \\
\bottomrule
\end{tabular}
\end{table}

Paired on the same questions of \cref{tab:browsecomp-baselines}, \cfgi{} is ahead of the trained release by 21.9 points [$+18.3$, $+25.7$], by 19.9 [$+16.3$, $+23.5$] when the answer of the release is kept exact, and ahead of our conversion by 33.6 [$+29.8$, $+37.3$].
It is ahead of TurboQuant by 6.5 points [$+3.4$, $+9.6$], and \cfgii{} and \cfgiii{} are level with TurboQuant ($+2.8$ [$-0.4$, $+6.0$] and $+1.2$ [$-1.9$, $+4.3$]).
Against our own original-cache run, the training-free \bellows{} changes by $-1.9$ points on Llama-3.1-8B and $-1.7$ on Mistral-7B.
\xkv{} was not run on this benchmark.

\paragraph{Compressing the generated answer.}
In all our results on BrowseComp-Plus the generated tokens are compressed once they leave the exact window.
\Cref{tab:browsecomp-modes} compares this with keeping the generated answer exact, from the same healed maps.
Keeping the answer exact matters on Qwen3-32B: its loss shrinks from 5.5 points to 0.8 with \cfgi{} and from 8.2 to 1.8 with \cfgiii.
This is the model and the setting of the result that \bellows{} publishes: 84.2\% at 7.4\by{} and 86.0\% at 14.6\by, against 85.5\% for its original cache, a change of $-1.3$ and $+0.5$ points.
Our original-cache run of the same model scores 83.6\%, and with the answer exact \cfgi, \cfgii{} and \cfgiii{} measure 12\by, 19\by{} and 28\by{} at the end of the answer.
When the answer is compressed, three to four times as many of its answers run to the limit of 1{,}024 tokens: 263 to 321 of the 830, against 81 with the original cache and 89 to 114 with the answer exact.
On the other three models the two modes differ by about 2 points at most, and no difference in favor of the exact answer is significant.
\Cref{fig:browsecomp} shows the first of the two columns for the three small models.

\begin{table}[!htbp]
\caption{BrowseComp-Plus with the generated answer compressed, as in the rest of the paper, and kept exact: change in accuracy against the original cache, in points, with 95\% intervals.
Shaded: the model on which the mode matters; bold: the difference between the two modes excludes zero.
\emph{Answer}: median length of the answer of the original model, in tokens.
With the answer exact the cache is larger at the end of the answer: \cfgi, \cfgii{} and \cfgiii{} then measure 12 to 15\by, 19 to 27\by{} and 28 to 45\by.}
\label{tab:browsecomp-modes}
\centering\small
\setlength{\tabcolsep}{4.5pt}
\begin{tabular}{@{}l r | l c | c c | c@{}}
\toprule
\textbf{Model} & \textbf{Answer} & \textbf{Configuration} & \textbf{Seeds} & \textbf{Answer compressed} & \textbf{Answer exact} & \textbf{Exact minus compressed} \\
\midrule
Llama-3.1-8B & 432 & \cfgi & 3 & $-1.9$ [$-4.8$, $+1.0$] & $-1.0$ [$-4.3$, $+2.2$] & $+0.9$ [$-1.5$, $+3.3$] \\
 & & \cfgii & 3 & $-5.6$ [$-8.8$, $-2.5$] & $-4.1$ [$-7.3$, $-1.1$] & $+1.5$ [$-0.6$, $+3.5$] \\
 & & \cfgiii & 3 & $-7.1$ [$-10.6$, $-3.7$] & $-5.0$ [$-8.0$, $-1.8$] & $+2.1$ [$-1.0$, $+5.3$] \\
\midrule
Mistral-7B & 74 & \cfgi & 3 & $-3.2$ [$-6.0$, $-0.6$] & $-3.5$ [$-6.2$, $-0.7$] & $-0.3$ [$-1.2$, $+0.5$] \\
 & & \cfgii & 3 & $-7.2$ [$-10.5$, $-4.1$] & $-7.6$ [$-10.8$, $-4.5$] & $-0.4$ [$-1.4$, $+0.7$] \\
 & & \cfgiii & 3 & $-7.1$ [$-10.2$, $-4.1$] & $-6.6$ [$-9.8$, $-3.5$] & $+0.5$ [$-0.6$, $+1.6$] \\
\midrule
Qwen3-8B & 16 & \cfgi & 3 & $-1.7$ [$-4.1$, $+0.7$] & $-2.9$ [$-5.2$, $-0.5$] & $\mathbf{-1.1}$ [$-2.5$, $-0.1$] \\
 & & \cfgii & 3 & $-2.7$ [$-5.3$, $-0.2$] & $-1.9$ [$-4.3$, $+0.4$] & $+0.8$ [$-1.0$, $+2.7$] \\
 & & \cfgiii & 3 & $-2.7$ [$-5.3$, $\phantom{+}0.0$] & $-1.8$ [$-4.5$, $+0.9$] & $+0.8$ [$-0.7$, $+2.4$] \\
\midrule
\rowcolor{black!10}Qwen3-32B & 605 & \cfgi & 1 & $-5.5$ [$-8.1$, $-3.0$] & $-0.8$ [$-3.3$, $+1.6$] & $\mathbf{+4.7}$ [$+2.0$, $+7.3$] \\
\rowcolor{black!10} & & \cfgii & 1 & $-7.5$ [$-10.4$, $-4.6$] & $-3.7$ [$-6.1$, $-1.4$] & $\mathbf{+3.7}$ [$+1.1$, $+6.4$] \\
\rowcolor{black!10} & & \cfgiii & 1 & $-8.2$ [$-11.1$, $-5.3$] & $-1.8$ [$-4.2$, $+0.7$] & $\mathbf{+6.4}$ [$+3.7$, $+9.2$] \\
\bottomrule
\end{tabular}
\tnote{Base recipe; 830 questions per cell.}
\end{table}

\section{LongBench per Task}
\label{app:pertask}

\Cref{tab:exact} gives the number of samples per task and model; the scores of the original models open each group of \cref{tab:longbench}.

\begin{table}[!htbp]
\caption{LongBench: number of samples per task and model (prompts of 4{,}000 to 32{,}000 tokens).
Tasks: Qasper, MultiFieldQA, NarrativeQA, HotpotQA, MuSiQue, 2WikiMQA, PassageRetrieval, GovReport, QMSum, LCC, RepoBench-P.}
\label{tab:exact}
\centering\small
\setlength{\tabcolsep}{4pt}
\begin{tabular}{@{}lrrrrrrrrrrrr@{}}
\toprule
 & Qsp & MFQ & NQA & HQA & MSQ & 2Wk & PsR & Gov & QMS & LCC & RBP & Total \\
\midrule
Llama-3.1-8B & 122 & 110 & 115 & 195 & 200 & 175 & 200 & 177 & 199 & 93 & 442 & 2{,}028 \\
Mistral-7B & 143 & 117 & 85 & 195 & 200 & 183 & 200 & 182 & 190 & 150 & 470 & 2{,}115 \\
Qwen2.5-7B & 125 & 111 & 115 & 195 & 200 & 178 & 200 & 180 & 199 & 96 & 444 & 2{,}043 \\
\bottomrule
\end{tabular}
\end{table}

\begin{table}[!htbp]
\caption{\ours{} on LongBench: share of the original score kept per task (\%), mean over healing seeds; values below 90 are in bold.
The rows of a model are its configurations, at the compression measured on LongBench.
Rows up to 47\by{} use the base recipe and rows at 74\by{} the extended recipe, unless the group says otherwise.}
\label{tab:pertask}
\centering\small
\setlength{\tabcolsep}{4pt}
\begin{tabular}{@{}rrrrrrrrrrrrrr@{}}
\toprule
Compr. & Qsp & MFQ & NQA & HQA & MSQ & 2Wk & PsR & Gov & QMS & LCC & RBP & Mean & Seeds \\
\midrule
\grp{14}{Llama-3.1-8B}
15\by & 92 & 94 & 95 & 100 & 114 & 98 & 100 & 97 & 101 & 106 & 109 & 100.5 & 3 \\
27\by & 94 & 97 & 93 & 98 & 100 & 99 & 100 & 93 & 103 & 106 & 104 & 98.7 & 3 \\
47\by & 95 & 97 & 93 & 97 & 104 & 96 & 99 & 93 & 102 & 108 & 104 & 98.9 & 3 \\
74\by & 93 & 92 & 95 & 98 & 117 & 94 & 90 & \textbf{83} & 102 & 107 & 109 & 98.2 & 3 \\
\grp{14}{Mistral-7B}
15\by & 95 & 105 & 97 & 103 & 95 & 97 & 100 & 99 & 100 & 98 & 98 & 99.0 & 3 \\
27\by & 98 & 103 & 96 & 102 & 95 & 100 & 99 & 95 & 100 & 97 & 99 & 98.6 & 3 \\
48\by & 100 & 102 & 99 & 103 & 90 & 100 & 97 & 94 & 100 & 98 & 101 & 98.3 & 3 \\
76\by & 93 & 98 & 103 & 98 & \textbf{88} & 98 & \textbf{84} & \textbf{85} & 99 & 94 & 99 & 94.5 & 3 \\
\grp{14}{Qwen2.5-7B}
15\by & 91 & 97 & 102 & 100 & 104 & 92 & 100 & 95 & 101 & 100 & 95 & 97.9 & 3 \\
27\by & 90 & 94 & 100 & 96 & 96 & \textbf{89} & 99 & 93 & 101 & 102 & 92 & 95.7 & 3 \\
47\by & \textbf{89} & 95 & 98 & 96 & 98 & 92 & 99 & \textbf{89} & 99 & 96 & \textbf{80} & 93.6 & 3 \\
74\by & \textbf{84} & \textbf{89} & 95 & 96 & 96 & \textbf{87} & \textbf{87} & \textbf{75} & 97 & 98 & 90 & 90.3 & 3 \\
\grp{14}{Qwen3-8B (\cfgii{} and \cfgiii{} only)}
27\by & 95 & 99 & 105 & 103 & 99 & 107 & 100 & 97 & 101 & 101 & 106 & 101.2 & 3 \\
47\by & 90 & 96 & 105 & 102 & 101 & 104 & 99 & 97 & 100 & 100 & 106 & 100.1 & 3 \\
\grp{14}{Qwen3-32B (base recipe at all three sizes)}
27\by & 97 & 98 & 101 & 93 & 97 & 102 & 98 & 95 & 102 & 100 & 104 & 98.8 & 2 \\
47\by & 96 & 100 & 100 & 95 & 100 & 101 & 98 & 94 & 103 & 100 & 105 & 99.1 & 2 \\
74\by & 96 & 99 & 98 & 93 & 97 & 96 & 101 & 95 & 101 & 100 & 102 & 98.1 & 2 \\
\grp{14}{Llama-3.1-70B (4-bit; base recipe at all three sizes)}
27\by & 97 & 98 & 98 & 100 & 99 & 102 & 99 & 91 & 101 & 102 & 104 & 99.4 & 2 \\
47\by & 98 & 99 & 100 & 98 & 99 & 100 & 99 & 91 & 102 & 102 & 103 & 99.2 & 2 \\
74\by & 99 & 97 & 104 & 99 & 97 & 100 & 98 & \textbf{86} & 99 & 103 & 101 & 98.6 & 2 \\
\bottomrule
\end{tabular}
\end{table}

The mean over tasks in \cref{tab:pertask} is the number of \cref{tab:longbench}; the two Qwen3 models are not in that table.
LCC and RBP use no chat template, and Qwen3-32B then writes its reasoning as text and scores 12 and 18; for this model the prompt of these two tasks is therefore followed by its empty thinking block, with which it scores 72 and 63.
Qwen3-8B answers them with code and needs no such change.
The largest values above 100 are of two kinds.
Where the original model scores low, a small absolute change is a large ratio: MuSiQue on Llama-3.1-8B, with an original score of 29, reaches 114\% and 117\%.
The two code tasks on Llama-3.1-8B are a different case: the original model scores 65 and 55 on them (\cref{tab:longbench}), and with our cache it scores 4\% to 9\% higher at every size.
We have not examined the cause of this gain.

For the three additional models every 95\% interval contains 100\%, and no lower bound is below 96.5\%.

\begin{figure}[!htbp]
\centering
\includegraphics{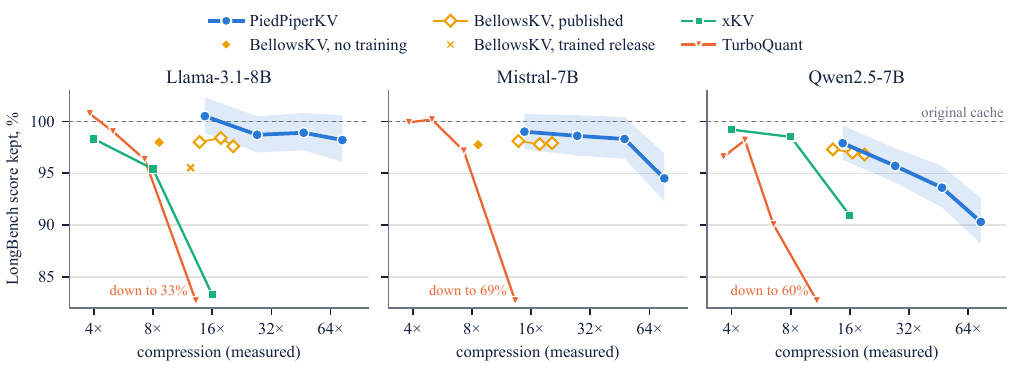}
\caption{LongBench score kept against measured compression on the three small models.
Band: 95\% interval of \ours{} over seeds and prompts.
Circles: \ours{} (base recipe up to 47\by, extended recipe at 74\by); filled diamonds: \bellows{} run by us; open diamonds: \bellows{} as published; cross: its trained release; squares: \xkv; triangles: TurboQuant.}
\label{fig:longbench}
\end{figure}

\section{Ablation Tables}
\label{app:ablations}

All variants store the same bytes per token as the full method.
``No healing'' uses the closed-form maps with 4-bit quantization.
The loss without healing is concentrated: at \sizeB, summarization of long reports keeps 79.5\% of its score, question answering over stories is next, and passage retrieval and code completion do not change.
The full method itself varies by 1.1 points between its three seeds (98.1\% to 99.2\%), so part of the gains of blocks of 8 and 32 layers, which have one seed, may be the seed; we did not repeat the runs.
\Cref{tab:ablation} gives the numbers behind ablations (1) to (3) and (5), and \cref{tab:tradeoff} those behind ablation (4), where the same bytes per token are divided between the width of the latent and the bits per number.

\begin{table}[!htbp]
\caption{Ablations on Llama-3.1-8B: change in the LongBench score kept against the full method with the same healing seed, in points, and perplexity ratio to the original model.
Bold rows differ from the full method beyond the 95\% interval.}
\label{tab:ablation}
\centering\small
\begin{tabular}{@{}l | c | c | c@{}}
\toprule
\multicolumn{4}{@{}l}{\textbf{At 27\by} (seed 1; full method 99.2\%; perplexity ratio 1.07) \textbf{and at 47\by} (seed 1)} \\
\midrule
\textbf{Change to the full method} & \textbf{Change} & \textbf{95\% interval} & \textbf{Perplexity} \\
\midrule
\textbf{No healing}, 27\by & $\mathbf{-2.0}$ & [$-3.5$, $-0.5$] & 1.21 \\
\textbf{Blocks of 1 layer}, 27\by & $\mathbf{-8.9}$ & [$-11.1$, $-6.6$] & 1.56 \\
\textbf{Blocks of 4 layers}, 27\by & $\mathbf{-1.7}$ & [$-3.2$, $-0.2$] & 1.15 \\
No hidden-state term, 27\by & $\phantom{+}0.0$ & [$-1.0$, $+1.2$] & 1.07 \\
\addlinespace[2pt]
\textbf{Blocks of 1 layer}, 47\by & $\mathbf{-8.2}$ & [$-10.3$, $-5.8$] & 1.57 \\
Blocks of 8 layers, 47\by & $+1.6$ & [$-0.1$, $+3.1$] & 1.10 \\
\textbf{Blocks of 32 layers}, 47\by & $\mathbf{+2.2}$ & [$+0.9$, $+3.6$] & 1.06 \\
\midrule
\multicolumn{4}{@{}l}{\textbf{At 47\by} (three seeds; full method 98.3, 98.1, 99.2\%; perplexity ratio 1.08)} \\
\midrule
\textbf{Change to the full method} & \textbf{Mean} & \textbf{Seeds 1, 2, 3} & \textbf{Perplexity} \\
\midrule
\textbf{No healing} & $\mathbf{-2.5}$ & $-2.5$, $-2.1$, $-3.0$ & 1.21 \\
Blocks of 4 layers & $-0.8$ & $-0.8$, $-0.7$, $-1.0$ & 1.16 \\
No hidden-state term & $-0.3$ & $-0.4$, $+0.8$, $-1.2$ & 1.08 \\
Quantization after healing & $+0.4$ & $+0.4$, $+0.7$, $\phantom{+}0.0$ & -- \\
\midrule
\multicolumn{4}{@{}l}{\textbf{At 74\by} (seed 1; full method 98.0\%; perplexity ratio 1.15)} \\
\midrule
\textbf{Change to the full method} & \textbf{Change} & \textbf{95\% interval} & \textbf{Perplexity} \\
\midrule
\textbf{No healing} & $\mathbf{-7.5}$ & [$-9.3$, $-5.7$] & 1.47 \\
\textbf{Blocks of 1 layer} & $\mathbf{-22.4}$ & [$-25.3$, $-19.6$] & 2.88 \\
\textbf{Blocks of 4 layers} & $\mathbf{-6.5}$ & [$-8.5$, $-4.6$] & 1.38 \\
\textbf{No hidden-state term} & $\mathbf{-2.0}$ & [$-3.3$, $-0.9$] & 1.15 \\
Quantization after healing & $+0.2$ & [$-0.8$, $+1.2$] & -- \\
\midrule
\multicolumn{4}{@{}l}{\textbf{At 74\by} (three seeds; full method 98.0, 98.2, 98.4\%; perplexity ratio 1.15)} \\
\midrule
\textbf{Change to the full method} & \textbf{Mean} & \textbf{Seeds 1, 2, 3} & \textbf{Perplexity} \\
\midrule
No look-up exercises & $+0.4$ & $+0.2$, $-0.2$, $+1.1$ & 1.12 \\
\bottomrule
\end{tabular}
\end{table}

\begin{table}[!htbp]
\caption{The same bytes per token split between latent width and bit width (Llama-3.1-8B, LongBench score kept, \%, one healing seed).
Halving the bit width doubles the width.
Best cell per budget in bold.}
\label{tab:tradeoff}
\centering\small
\begin{tabular}{@{}l | l | ccc@{}}
\toprule
\textbf{Bytes per token} & \textbf{Quantizer} & \textbf{2 bits} & \textbf{4 bits} & \textbf{8 bits} \\
\midrule
2{,}048 (47\by) & uniform & 96.0 & 98.3 & \textbf{99.1} \\
 & TurboQuant & -- & 98.8 & -- \\
\midrule
1{,}024 (74\by) & uniform & 95.1 & 98.0 & 92.8 \\
 & TurboQuant & \textbf{98.3} & -- & -- \\
\bottomrule
\end{tabular}
\tnote{Differences of 2 points or more are outside the 95\% interval, so 4 and 8 bits are level at the larger budget.}
\end{table}

\section{The Tasks of KVTC}
\label{app:kvtc}

\Cref{tab:kvtc} gives the numbers behind \cref{fig:kvtc}, with the compression counted in both ways.
The prompts have 5{,}000 to 52{,}000 tokens with an exact window of 132 tokens, the window KVTC uses, so the whole-cache compression is lower here than on LongBench.
We follow the settings of its paper: the base Llama-3.1-8B model, no worked example for the key look-up, one for variable tracking and two for question answering.
The paper does not say which of the 100 keys each prompt asks for; in our prompts the asked position cycles through all of them.

\begin{table}[!htbp]
\caption{The three tasks of KVTC on Llama-3.1-8B: change in score against the original cache, in points; the smaller loss of each pair is in bold.
\ours: mean of two healing seeds, 500 prompts per task.
KVTC: copied from Table 2 of its paper.
Compression is given over the compressed tokens and for the whole cache: for \ours{} pooled over the three tasks, for KVTC the range over the five tasks of its paper.}
\label{tab:kvtc}
\centering\small
\begin{tabular}{@{}l | c c | ccc@{}}
\toprule
\textbf{Method} & \textbf{Compressed tokens} & \textbf{Whole cache} & \textbf{Key look-up} & \textbf{Variable tracking} & \textbf{Qasper} \\
\midrule
Original cache, our run (score) & 1\by & 1\by & 99.6 & 99.9 & 44.7 \\
Original cache, KVTC's paper (score) & 1\by & 1\by & 99.4 & 99.8 & 40.4 \\
\midrule
\cfgii & 32\by & 22\by & $-1.4$ & $-1.2$ & $\mathbf{+1.3}$ \\
KVTC, 32\by{} setting & 34--44\by & 5--29\by & $\mathbf{-0.3}$ & $\mathbf{-0.9}$ & $-1.0$ \\
\midrule
\cfgiii & 64\by & 34\by & $\mathbf{-4.3}$ & $\mathbf{-1.6}$ & $\mathbf{+0.2}$ \\
KVTC, 64\by{} setting & 60--88\by & 5--45\by & $-9.2$ & $-3.9$ & $-2.6$ \\
\midrule
\cfgiv & 128\by & 46\by & $-31.9$ & $-3.1$ & $-3.4$ \\
\bottomrule
\end{tabular}
\end{table}

\section{The Value Correction below One Million Tokens}
\label{app:bias}
\Cref{tab:bias-short} gives the retrieval results below one million tokens, on the model of \cref{tab:long}.
Without the correction, \cfgii{} and \cfgiii{} are level with the original cache up to 524{,}288 tokens: the likelihood of the correct answer changes by 0.02 at most and every interval includes zero.
\cfgiv{} is 0.05 to 0.09 behind.
The correction makes no measurable difference at these lengths, since the likelihood is the same with and without it.
At 524{,}288 tokens the score is lower with the correction (51.0 against 61.2 for \cfgii) while the likelihood is unchanged; with 8 prompts per task we do not read this as an effect of the correction.
The correction is therefore needed at one million tokens and above.

\begin{table}[!htbp]
\caption{Retrieval at 131{,}072 to 524{,}288 tokens without the value correction and with it (one mean per 65{,}536 tokens).
Mean of four tasks on 32 prompts per length, one healing run of the extended recipe.
The last two columns are the change in negative log-likelihood of the correct answer against the original cache, with 95\% intervals; lower is better.}
\label{tab:bias-short}
\centering\small
\begin{tabular}{@{}r l r | c c | l l@{}}
\toprule
 & & & \multicolumn{2}{c|}{\textbf{Score (\%)}} & \multicolumn{2}{c}{\textbf{Loss in answer log-likelihood [95\%]}} \\
\textbf{Tokens} & \textbf{Method} & \textbf{Cache} & no corr. & corr. & no correction & correction \\
\midrule
131{,}072 & Original & 17\,GB & \multicolumn{2}{c|}{74.2} & & \\
 & \cfgii & 0.55\,GB & 72.9 & 71.9 & $+0.01$ [$-0.02$, $+0.05$] & $-0.01$ [$-0.04$, $+0.03$] \\
 & \cfgiii & 0.28\,GB & 71.1 & 68.2 & $+0.01$ [$-0.04$, $+0.07$] & $+0.01$ [$-0.04$, $+0.06$] \\
 & \cfgiv & 0.14\,GB & 71.1 & 72.7 & $+0.09$ [$+0.01$, $+0.18$] & $+0.06$ [$-0.01$, $+0.14$] \\
\midrule
262{,}144 & Original & 34\,GB & \multicolumn{2}{c|}{71.6} & & \\
 & \cfgii & 1.1\,GB & 70.6 & 78.6 & $+0.02$ [$-0.05$, $+0.09$] & $+0.01$ [$-0.04$, $+0.06$] \\
 & \cfgiii & 0.55\,GB & 72.1 & 75.3 & $+0.01$ [$-0.06$, $+0.08$] & $+0.01$ [$-0.03$, $+0.06$] \\
 & \cfgiv & 0.28\,GB & 69.3 & 70.6 & $+0.07$ [$-0.02$, $+0.16$] & $+0.04$ [$-0.03$, $+0.14$] \\
\midrule
524{,}288 & Original & 69\,GB & \multicolumn{2}{c|}{63.5} & & \\
 & \cfgii & 2.2\,GB & 61.2 & 51.0 & $+0.01$ [$-0.08$, $+0.10$] & $+0.02$ [$-0.06$, $+0.10$] \\
 & \cfgiii & 1.1\,GB & 64.8 & 59.4 & $-0.01$ [$-0.11$, $+0.08$] & $\phantom{+}0.00$ [$-0.09$, $+0.07$] \\
 & \cfgiv & 0.55\,GB & 60.7 & 52.9 & $+0.05$ [$-0.04$, $+0.15$] & $+0.05$ [$-0.06$, $+0.18$] \\
\bottomrule
\end{tabular}
\end{table}

\section{Structure of the Original Cache}
\label{app:structure}
Two properties of the original cache stand behind the choices of \cref{sec:latent}: the position rotation makes keys harder to compress, and the layers of a block share most of their principal directions.
We measured both on the original models, on 12 texts of 4{,}096 tokens drawn in equal parts from the books, encyclopedia articles and code that the healing texts come from.
For a matrix with one row per token, we count the principal directions that hold 90\% of its energy (the sum of its squared entries), leaving out the first 4 tokens.
For a block, its layers are put side by side, each scaled to unit energy, with the blocks cut as the method cuts them.
\Cref{tab:structure} gives the counts.

\begin{table}[!htbp]
\caption{Principal directions that hold 90\% of the energy, per text of 4{,}096 tokens (mean over 12 texts).
For a block, the count is followed by its share of the sum of the counts of its layers; a fully shared set would give 12.5\% for 8 layers and 6.25\% for 16.
The keys of a block are counted before the rotation.
The second block of Qwen2.5-7B has 12 layers.}
\label{tab:structure}
\centering\small
\setlength{\tabcolsep}{4.5pt}
\begin{tabular}{@{}l c | c c c | c c | c c@{}}
\toprule
 & & \multicolumn{3}{c|}{\textbf{One layer}} & \multicolumn{2}{c|}{\textbf{Block of 8 layers}} & \multicolumn{2}{c}{\textbf{Block of 16 layers}} \\
\textbf{Model} & $C$ & \textbf{Keys before} & \textbf{Keys after} & \textbf{Values} & \textbf{Keys} & \textbf{Values} & \textbf{Keys} & \textbf{Values} \\
\midrule
Llama-3.1-8B & 1024 & 24 & 98 & 312 & 29 (15.0\%) & 675 (27.0\%) & \textbf{35 (8.9\%)} & \textbf{849 (17.0\%)} \\
Mistral-7B & 1024 & 27 & 106 & 324 & 33 (15.0\%) & 711 (27.3\%) & \textbf{38 (8.6\%)} & \textbf{894 (17.2\%)} \\
Qwen2.5-7B & 512 & 26 & 78 & 205 & 32 (17.3\%) & 517 (36.0\%) & \textbf{37 (10.1\%)} & \textbf{732 (25.5\%)} \\
\bottomrule
\end{tabular}
\end{table}

\textbf{The rotation.}
Before the rotation, 90\% of the energy of a layer's keys lies in 24 to 27 directions, 2 to 5\% of the width $C$.
After it, the same keys need 78 to 106 directions, 3.0 to 4.0 times as many.
ShadowKV finds the same order on Llama-3.1-8B: the spectrum of the keys before the rotation decays faster than that of the keys after it, of the values and of the layer inputs \citep{sun2024shadowkv}.
\citet{krishnan2026tensor} report that keys compressed after the rotation have a 41 to 64\% higher reconstruction error than keys compressed before it, at the same size, on Mistral-7B and Llama-2-13B.
The cause is that the rotation turns each pair of coordinates by an angle that depends on the position, so one content at different positions gives different vectors.
In the extreme case a context that repeats one key at every position has rank 1 before the rotation and, once it is longer than the width of a head, full rank after it, because the rotated coordinates are sinusoids of distinct frequencies in the position.
On real text the increase is smaller, since the slow pairs barely turn within a context.

\textbf{Sharing across layers.}
The keys of a block of 16 layers need 35 to 38 directions, less than one and a half times the 24 to 27 that one layer needs, and 9 to 10\% of what the 16 layers need one by one.
All layers of a model together need only 38 to 44.
Values overlap less: a block of 16 layers needs 730 to 890 directions, 17 to 26\% of the sum of its layers.
The value counts grow with the length of the text, which the key counts do not: on texts of 2{,}048 tokens a block of 16 layers needs 520 to 600 directions for its values and 34 to 37 for its keys.
Counted over 24 texts pooled together, the keys of a block still fit in 65 to 77 directions, whereas its values need 1{,}800 to 2{,}700, since different texts use different value directions.

\textbf{What the counts do not predict.}
The energy of a matrix is a poor guide to the size of the latent, in both directions.
On Llama-3.1-8B the key latent of a block holds 512 to 2{,}048 numbers, many times the 38 directions that hold 90\% of the key energy of the whole model.
In the other direction, the value latent of \cfgiv{} holds 512 numbers per block, fewer than the 849 directions of its values (\cref{sec:ablations}).
The counts do not separate the models either.
Qwen2.5-7B has nearly the same key shares as Llama-3.1-8B.
Yet when the 16 layers of a block share one set of coefficients in a basis computed on the text itself, with no training and with the basis not counted in the size, a 16\by{} smaller cache leaves the perplexity of Llama-3.1-8B unchanged and raises that of Mistral-7B by 7\% and that of Qwen2.5-7B by 59\% (mean of six texts; 1.18 to 2.04 times on Qwen2.5-7B).
Redundancy makes a small shared latent possible, and healing is what finds one that the model can use.

\end{document}